%% file: main.tex
\documentclass[11pt,letterpaper]{article}
\usepackage[margin=1in]{geometry}

\usepackage[utf8]{inputenc}
\usepackage[T1]{fontenc}
\usepackage{mathpazo}
\usepackage[svgnames,table]{xcolor}
\usepackage[comma,authoryear,compress]{natbib}
\usepackage{wrapfig}
\usepackage{algorithm}
\usepackage{algorithmicx}
\usepackage{algpseudocode}
\usepackage{microtype}
\usepackage{graphicx}
\expandafter\def\csname ver@subfig.sty\endcsname{}
\usepackage{booktabs}
\usepackage{float}
\usepackage{bigstrut}
\usepackage{amsmath,amssymb,amsfonts,mathtools,amsthm,mathrsfs,nicefrac,dsfont}
\usepackage{enumitem}
\usepackage{fdsymbol}
\usepackage{lipsum}
\usepackage{stackengine}
\usepackage[font=small,labelfont=bf]{caption}
\usepackage{adjustbox}
\usepackage{rotating}
\usepackage{makecell}
\usepackage{url}
\usepackage{svg}
\usepackage{multirow}
\usepackage{fancyhdr}
\usepackage{fontawesome5}
\usepackage[most]{tcolorbox}
\usepackage{fvextra}
\usepackage{pifont}
\usepackage{hyperref}
\definecolor{YaleBlue}{HTML}{00356B}
\definecolor{lightblue}{rgb}{0.22,0.45,0.70}
\definecolor{Gray}{gray}{0.95}
\definecolor{Cornsilk}{rgb}{1.0,0.97,0.86}
\definecolor{AbsPurple}{HTML}{6C3FC5}
\definecolor{EvoBlueDark}{HTML}{073477}
\definecolor{EvoBlue}{HTML}{1457C5}
\definecolor{EvoBlueBright}{HTML}{1675F2}
\definecolor{EvoIndigo}{HTML}{414FEA}
\definecolor{EvoPurple}{HTML}{7025D9}

\newcommand{\EvoSynthWordmark}{%
  \textcolor{EvoBlueDark}{E}%
  \textcolor{EvoBlueDark}{v}%
  \textcolor{EvoBlue}{o}%
  \textcolor{EvoBlueBright}{S}%
  \textcolor{EvoBlueBright}{y}%
  \textcolor{EvoIndigo}{n}%
  \textcolor{EvoPurple}{t}%
  \textcolor{EvoPurple}{h}%
}
\newcommand{\modelwithlogo}[2]{%
  \raisebox{-0.15\height}{\includegraphics[height=1.1em]{#1}}\hspace{0.3em}#2%
}
\newsavebox{\ablationtab}
\hypersetup{
  colorlinks=true,
  citecolor=YaleBlue,
  linkcolor=YaleBlue,
  urlcolor=YaleBlue
}
\usepackage[all]{hypcap}
\usepackage{cleveref}

\input{macro}

\tcbset{aibox/.style={enhanced,colback=Gray,colframe=lightblue,
  fonttitle=\bfseries,arc=2mm,boxrule=0.8pt}}
\newtcolorbox{AIbox}[2][]{aibox,title=#2,#1}

\makeatletter
\newcommand{\runningtitle}[1]{\gdef\@runningtitle{#1}}
\def\@runningtitle{}
\def\@affils{}
\newif\if@firstaffil \@firstaffiltrue
\newcommand{\affil}[2][]{%
  \if@firstaffil\@firstaffilfalse\else\g@addto@macro\@affils{\quad}\fi
  \g@addto@macro\@affils{\textsuperscript{#1}#2}}
\def\@corrauth{}
\newcommand{\correspondingauthor}[1]{\gdef\@corrauth{#1}}
\newcommand{\titlelinks}{}
\renewcommand{\maketitle}{%
  \thispagestyle{plain}
  \begin{center}

    \rule{\textwidth}{0.4pt}

    \vspace{0.35cm}

    \parbox{0.98\textwidth}{%
      \centering
      {\LARGE\bfseries
        \IfFileExists{figures/icon/evosynth.png}{%
          \raisebox{-0.12\height}{%
            \includegraphics[height=1.05em]{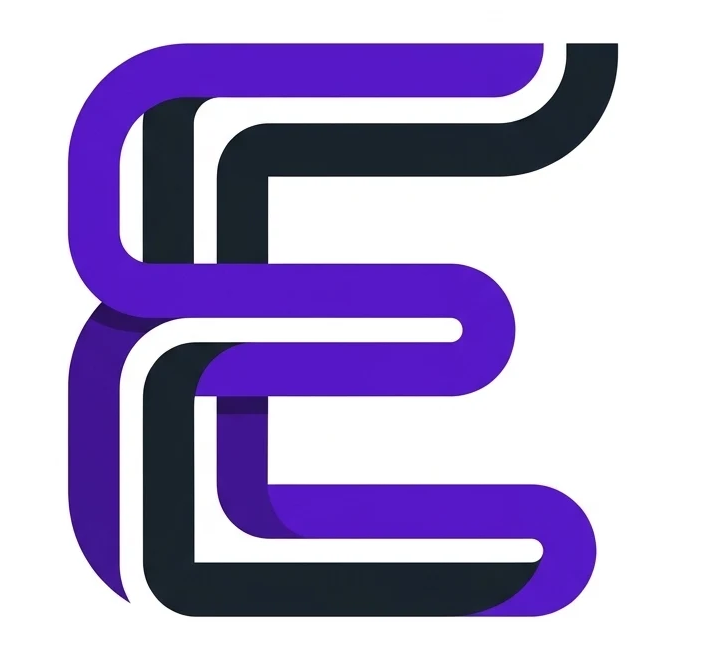}%
          }%
          \hspace{0.10em}%
        }{}%
        \EvoSynthWordmark:
        \hspace{0.12em}%
        \textcolor{black}{\@title}%
        \par
      }%
    }

    {\normalsize \@author\par}

    \vspace{0.3cm}

    {\normalsize \@affils\par}

    \vspace{1mm}
    {\footnotesize
      \textsuperscript{*}Equal contribution.
      \qquad
      \textsuperscript{\dagger}Corresponding authors.
      \par
    }
    \titlelinks

    \ifx\@corrauth\@empty\else
      \vspace{2mm}\par
      {\footnotesize \faEnvelope\ \@corrauth\par}
    \fi

  \end{center}

  \vspace{-0.3cm}
}

\newtcolorbox{abstractbox}{
  enhanced, breakable,
  colback=white, colframe=AbsPurple,
  boxrule=0.9pt, arc=4mm,
  left=5mm, right=5mm, top=2.5mm, bottom=2.5mm,
  before skip=6pt, after skip=10pt}
\renewenvironment{abstract}{%
  \begin{abstractbox}
  \begin{center}{\large\bfseries\color{AbsPurple}Abstract}\end{center}
  \vspace{-2mm}\small}{\end{abstractbox}}

\usepackage{titlesec}
\titleformat{\section}{\Large\bfseries\color{AbsPurple}}{\thesection}{0.8em}{}
\titleformat{\subsection}{\large\bfseries\color{AbsPurple}}{\thesubsection}{0.8em}{}
\titleformat{\subsubsection}{\normalsize\bfseries\color{AbsPurple}}{\thesubsubsection}{0.8em}{}
\titlespacing*{\section}{0pt}{1.6ex plus .5ex minus .2ex}{1ex plus .2ex}
\titlespacing*{\subsection}{0pt}{1.4ex plus .5ex minus .2ex}{0.8ex plus .2ex}
\titlespacing*{\subsubsection}{0pt}{1.2ex plus .5ex minus .2ex}{0.6ex plus .2ex}

\fancypagestyle{plain}{\fancyhf{}\fancyfoot[C]{\thepage}}

\title{Self-Evolving Data Synthesis for Tool-Use Agents via Capability Diagnosis}
\runningtitle{EvoSynth: Self-Evolving Data Synthesis for Tool-Use Agents via Capability Diagnosis}
\author{%
  Yifan Zhou$^{1,*}$,
  Wenhao Wang$^{2,*}$,
  Ruiwen Hu$^3$,
  Yaxin Du$^1$,
  Yijun Lu$^1$,
  Lifeng Fan$^4$,
  Siheng Chen$^{1,\dagger}$}
\affil[1]{Shanghai Jiao Tong University}
\affil[2]{Zhejiang University}
\affil[3]{Tsinghua University}
\affil[4]{State Key Laboratory of General Artificial Intelligence, BIGAI}

\begin{document}
\maketitle

\input{sections/abstract}
\input{sections/introduction}
\input{sections/relatedwork}
\input{sections/method}
\input{sections/experiments}
\input{sections/conclusion}


\clearpage
\bibliography{main}

\input{sections/appendix}

\end{document}

%% file: macro.tex
\newcommand{\x}{\mathbf{x}}

\definecolor{blanchedalmond}{rgb}{1.0, 0.92, 0.8}
\definecolor{carmine}{rgb}{0.59, 0.0, 0.09}
\definecolor{lightblue}{rgb}{0.22,0.45,0.70}%

\renewcommand{\mathbf}{\boldsymbol}

\makeatletter
\def\Ddots{\mathinner{\mkern1mu\raise\p@
\vbox{\kern7\p@\hbox{.}}\mkern2mu
\raise4\p@\hbox{.}\mkern2mu\raise7\p@\hbox{.}\mkern1mu}}
\makeatother

\definecolor{amaranth}{rgb}{0.9, 0.17, 0.31}
\definecolor{antiquebrass}{rgb}{0.8, 0.58, 0.46}
\definecolor{antiquefuchsia}{rgb}{0.57, 0.36, 0.51}
\definecolor{chromeyellow}{rgb}{0.31, 0.47, 0.26}

%% file: sections/abstract.tex
\begin{abstract}
Automated data synthesis helps improve LLMs on long-horizon tool-use tasks, yet existing methods often fail to target specific weaknesses while relying on costly executable environments. To address these limitations, we propose \textsc{EvoSynth}, a self-evolving, execution-free data synthesis framework that can dynamically adjust the synthetic distribution of training data based on the current capabilities and weaknesses of the model. \textsc{EvoSynth} maintains a hierarchical capability evolution tree (HCET), by analyzing the model's evaluation failures, refining the generalized capability nodes into more specific capability sub-nodes, and using these capability nodes to guide data synthesis, thereby specifically addressing the model's weaknesses. Additionally, we introduce an LLM-based World Simulator to directly simulate the observations from environment when model interacting with tools. By combining the synthesized target trajectories with historical datasets, \textsc{EvoSynth} uses only supervised fine-tuning to train the Qwen3-8B model, achieving the highest performance improvements of +26.80\%, +34.31\%, +19.02\%, and +5.91\% on MCP-Universe, MCP-Atlas, Claw-Eval, and Toolathlon respectively. This model outperforms all 8B to 14B parameter-scale agent training baselines in multiple benchmark tests and achieves even better performance on some tasks than much larger foundation models.
\vspace{0.2cm}

\faEnvelope\ \textbf{Contact:} yifanzhou0926@sjtu.edu.cn, sihengc@sjtu.edu.cn

\faGithub\ \textbf{GitHub:}
\href{https://github.com/justLittleWhite/EvoSynth}{https://github.com/justLittleWhite/EvoSynth}

\end{abstract}

%% file: sections/introduction.tex
\section{Introduction}
\label{sec:intro}

\begin{figure*}[t]
    \centering
    \includegraphics[width=1\textwidth]{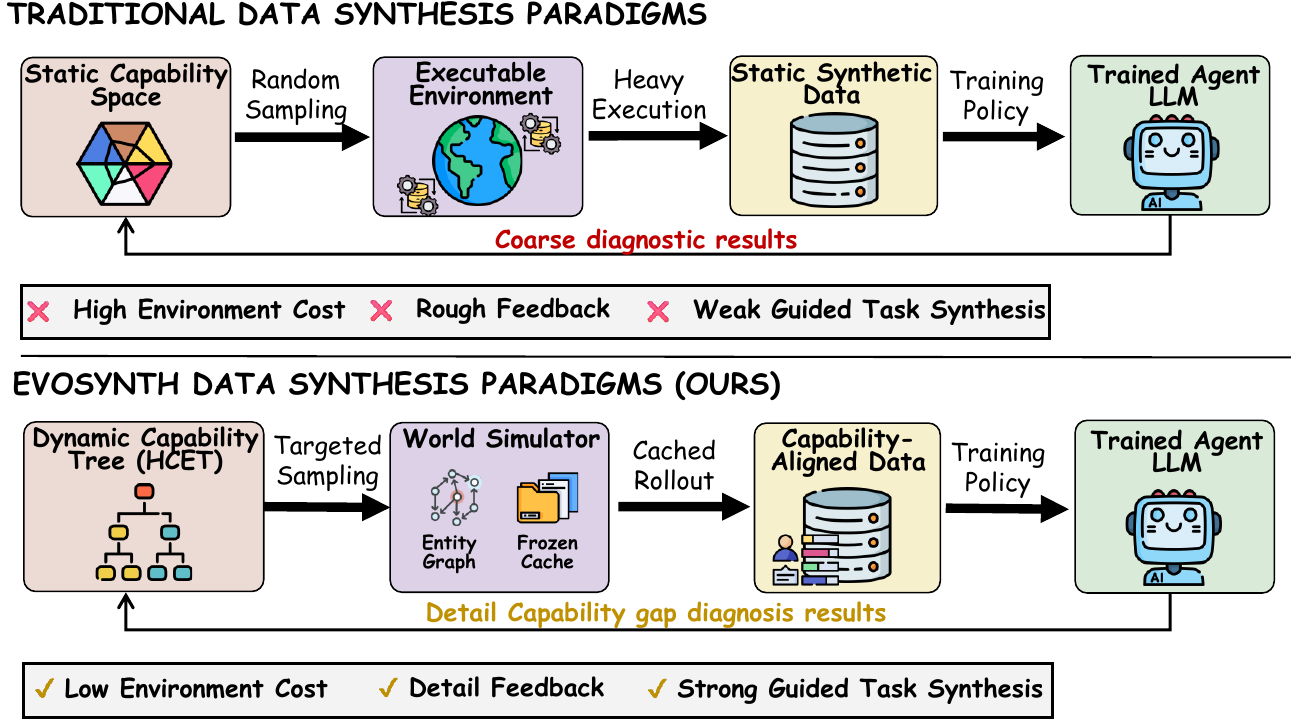}
    \caption{Comparison between prior data synthesis pipelines and \textsc{EvoSynth}. \textbf{Top:} Existing methods sample from a fixed capability space and rely on costly executable environment, while coarse feedback fails to steer synthesis toward specific weaknesses. \textbf{Bottom:} \textsc{EvoSynth} runs a self-evolving loop in which failure diagnosis dynamically expands HCET and our World Simulator generates targeted, state-consistent trajectories without executable environment.}
    \label{fig:paradigm-contrast}
\end{figure*}

Long-horizon tool use requires language models to chain multiple APIs, track intermediate states, and adjust their plans across turns rather than answering in a single step~\citep{yao2022react, schick2023toolformer, qin2024toolllm, lu2025toolsandbox, du2026hypertool}. To supply multi-turn supervision at scale, automated data synthesis has evolved from generating one-off static corpora~\citep{huang2025toolace, xu2025funreason, xu2026toucan, liang2026unitoolcall} to iteratively updating training data from evaluation feedback~\citep{shinn2023reflexion, wang2025socraticzero, yue2026drzero, yan2026openskill, zhong2026skilllearnbench, ping2026gradus}. Yet both static and iterative pipelines remain limited on two fronts (Figure~\ref{fig:paradigm-contrast}, top). First, \emph{capability targeting stays coarse}. Static synthesis fixes the task distribution before training, even though a model's remaining errors shift toward harder cross-tool compositions once routine calls are learned; iterative methods incorporate feedback, but mostly reweight sampling ratios or adjust difficulty across predefined task categories rather than isolating specific failure modes~\citep{dong2026agent, yan2026openskill, ping2026gradus}. Second, \emph{environment grounding faces a cost--consistency trade-off}: programmatic synthesis builds executable sandboxes and databases for reliable state transitions, but incurs heavy engineering and runtime overhead across rounds~\citep{trivedi2024appworld, song2026envscaler, wang2026awm, dong2026agent, xu2026envfactory}; unconstrained LLM simulators avoid external backends, yet their predicted outputs often drift in state over multi-turn rollouts~\citep{xu2026envace, zuo2026qwenagentworld}.

We propose \textsc{EvoSynth}, a self-evolving, execution-free synthesis framework that pairs failure-driven capability evolution with state-consistent world simulation (Figure~\ref{fig:paradigm-contrast}, bottom). Instead of reweighting fixed task buckets, \textsc{EvoSynth} organizes capabilities in a \textbf{Hierarchical Capability Evolution Tree (HCET)} and updates its structure directly from evaluation failures. At the end of each round, a diagnosis agent inspects failed trajectories to identify where the policy falls short: coarse nodes that mask recurring error patterns are split into specialized child nodes, while uncovered skill dimensions are added as new base branches under the root. Across rounds, nodes move through \textit{Active}, \textit{Maintenance}, and \textit{Retired} states: synthesis quotas concentrate on unresolved weaknesses, while verified trajectories from mastered branches stay in a historical pool to prevent forgetting.

Guided by the updated capability quotas, an LLM-based \textbf{World Simulator} synthesizes multi-turn trajectories without external backends. Starting from tool schemas and a compact initial entity world, the simulator generates tool responses conditioned on prior observations, checks cross-tool consistency, and freezes verified outputs in an observation cache. This cache-backed design enforces consistency at two levels: tool calls explored during task construction return identical outputs when revisited during rollout, and newly triggered calls within an episode agree with established entity attributes. Together, HCET and the World Simulator support iterative rounds of failure diagnosis, tree refinement, trajectory synthesis, and policy training without building executable sandboxes.

We evaluate \textsc{EvoSynth} across four agentic benchmarks---MCP-Universe~\citep{luo2025mcp}, MCP-Atlas~\citep{bandi2026mcp}, Claw-Eval~\citep{ye2026claw}, and Toolathlon~\citep{li2025toolathlon}---by fine-tuning Qwen3-8B~\citep{yang2025qwen3} with supervised fine-tuning (SFT) alone. We run evolution separately on MCP-Universe and MCP-Atlas and test each resulting model zero-shot on the remaining unseen benchmarks. Both \textsc{EvoSynth}-8B models outperform all 8B--14B agentic training baselines on every benchmark, reaching up to 36.60\% on MCP-Universe (+26.80 points over Qwen3-8B), 48.91\% Pass@75 on MCP-Atlas (+34.31), 57.38\% on Claw-Eval (+19.02), and 6.90\% on Toolathlon (+5.91). Despite its 8B scale, \textsc{EvoSynth}-8B (Univ.) matches or exceeds GPT-OSS-120B~\citep{agarwal2025gpt} across all four benchmarks, outperforms Qwen3-235B-A22B on three of the four suites, and surpasses Nemotron-3-Super~\citep{blakeman2025nvidia} on Claw-Eval (55.60\% vs.\ 53.80\%) while matching it on MCP-Universe (36.60\%).

Our main contributions are as follows:
\begin{itemize}[topsep=0.1em,itemsep=0.01em,leftmargin=1em]
    \item We propose \textsc{EvoSynth}, an execution-free self-evolving synthesis framework built around a \textbf{Hierarchical Capability Evolution Tree (HCET)} that splits coarse failure nodes, adds missing skill branches, and manages node lifecycles to focus data generation on unresolved model weaknesses.
    \item We design a cache-backed \textbf{World Simulator} that grounds simulated tool outputs in a compact initial entity world and freezes verified observations in an episode cache, so multi-turn rollouts stay state-consistent without executable sandboxes.
    \item Using SFT alone on Qwen3-8B, \textsc{EvoSynth}-8B surpasses five 8B--14B agentic training methods across four benchmarks (up to +34.31 points over Qwen3-8B), generalizes zero-shot to unseen suites, and matches or outperforms foundation models over $10\times$ its size.
\end{itemize}

%% file: sections/relatedwork.tex
\section{Related Work}

\subsection{Agentic Data Synthesis}

Agentic data synthesis provides scalable supervision for agents that must compose diverse tools over multiple turns. Recent work improves trajectory quality by scaling data diversity, decomposing learning objectives, or validating traces against API specifications and execution rules~\citep{xu2026toucan,huang2025toolace,xu2025funreason,ouajdi2026execution,thimmaraju2026enterprisesynth}. However, most of these pipelines generate and filter a static dataset prior to training, so evaluation failures never reshape subsequent data generation. In contrast, \textsc{EvoSynth} uses capability diagnosis to refine the capability structure itself and guide the next round of synthesis.

\subsection{Environment Simulation for Agents}

Environment simulation for tool-using agents generally follows two paths. Programmatic approaches build executable sandboxes with explicit state transitions, databases, and validators, offering reliable interaction at the cost of heavy sandbox construction and verification~\citep{song2026envscaler,wang2026awm,xu2026envfactory}. Model-based approaches avoid this overhead by using a language or policy model to predict tool outputs directly from context~\citep{xu2026envace,zuo2026qwenagentworld}. \textsc{EvoSynth} builds on this LLM-based paradigm, generating tool responses from tool information and a compact initial entity world. Unlike unconstrained simulators, however, it checks each accepted response against established facts and freezes it in an observation cache for reuse. This design keeps LLM simulation lightweight while preventing state drift and enabling deterministic replay without external backends.

\subsection{Feedback-Driven Self-Evolution}

Feedback-driven methods use execution or evaluation signals to filter trajectories, refine skills, or adjust task difficulty across iterations~\citep{yan2026openskill,wang2025socraticzero,yue2026drzero,zhong2026skilllearnbench,ping2026gradus}. While they enable iterative improvement, their feedback operates within a predefined task or capability structure, changing what gets sampled without altering how capabilities are represented. By contrast, our Hierarchical Capability Evolution Tree (HCET) uses capability diagnosis to split coarse nodes into finer-grained sub-capabilities and retire mastered branches, directly steering synthesis toward unresolved weaknesses.

%% file: sections/method.tex
\begin{figure*}[t]
    \centering
    \IfFileExists{figures/overview.pdf}{%
        \includegraphics[width=\textwidth]{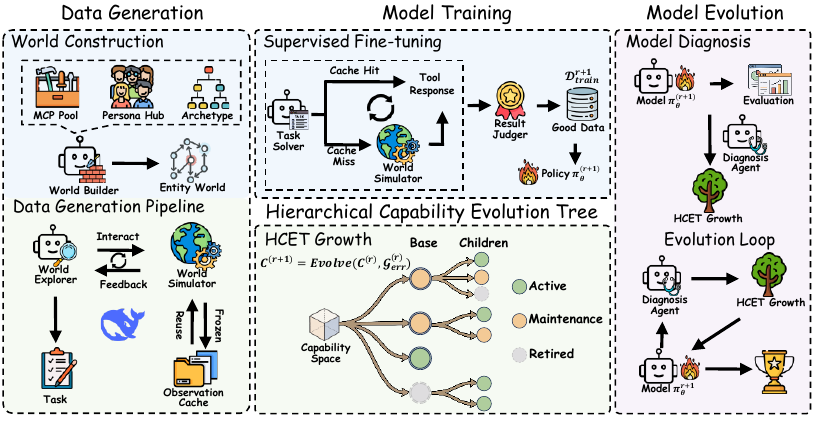}%
    }{\fbox{\begin{minipage}{\textwidth}\centering\small Overview figure unavailable.\end{minipage}}}
    \caption{Overview of \textsc{EvoSynth}. Each round executes three stages: sampling from the MCP pool, persona hub, and Archetype from HCET to construct an entity world for task synthesis via the World Simulator and observation cache, performing cache-assisted rollout and filtering for SFT, and diagnosing failures to grow HCET for the next round.}
    \vspace{-0.5cm}
    \label{fig:method-overview}
\end{figure*}

\section{Methodology}
\label{sec:method}

\textsc{EvoSynth} couples two core components: (i) an \emph{HCET} that tracks model weaknesses to guide data curation, and (ii) a \emph{World Simulator} that grounds multi-step tool interactions in a state-consistent entity world (Figure~\ref{fig:method-overview}). Below, we formalize the iterative loop (\S\ref{sec:formulation}), then detail diagnosis-driven HCET evolution (\S\ref{sec:evolution}), task synthesis via world simulation (\S\ref{sec:materialization}), and rollout and training (\S\ref{sec:training}).

\subsection{Problem Formulation}
\label{sec:formulation}

Given an MCP server pool $\mathcal{M}$ providing callable tools across domains, our goal is to synthesize multi-turn tool-use trajectories $\tau$ over these tools to iteratively optimize an agent policy $\pi_{\theta}$. Effective optimization requires synthetic data that satisfies two criteria: (i) \emph{weakness targeting}, focusing supervision on the policy's evolving capability gaps, and (ii) \emph{state consistency}, ensuring that simulated tool observations agree with a shared world state across steps.

Rather than synthesizing all data at once, \textsc{EvoSynth} operates over rounds $r \ge 0$ using an HCET $\mathcal{C}^{(r)}$ and an episode-level \emph{Entity World} $W_0$ paired with an observation cache $\mathcal{L}$. In each round, we diagnose evaluation failures $\mathcal{F}^{(r)}$ of $\pi_{\theta}^{(r)}$ to evolve $\mathcal{C}^{(r+1)}$ and allocate synthesis quotas $\mathcal{Q}^{(r+1)}$, which guide targeted trajectory synthesis $\Delta\mathcal{D}^{(r+1)}$ over $W_0$:
\begin{equation}
\mathcal{F}^{(r)} \;\xrightarrow{\text{Diagnose \& Evolve}}\;
\bigl(\mathcal{C}^{(r+1)}, \mathcal{Q}^{(r+1)}\bigr) \;\xrightarrow{\text{Simulate \& Rollout}}\;
\Delta\mathcal{D}^{(r+1)} \;\xrightarrow{\text{Mix \& Train}}\;
\pi_{\theta}^{(r+1)}.
\label{eq:recursive-loop}
\end{equation}

\subsection{Diagnosis-Driven Self-Evolution}
\label{sec:evolution}

\vspace{-0.2cm}
\paragraph{Model Diagnosis.}
After evaluating $\pi_{\theta}^{(r)}$, a Diagnosis Agent inspects each failed trajectory $\tau \in \mathcal{F}^{(r)}$ to identify the failure cause (e.g., premature termination, hallucinated arguments, or misread evidence) and map it onto $\mathcal{C}^{(r)}$ as a matched node $\hat{u} \in \mathcal{V}^{(r)} \cup \{\varnothing\}$ and coverage label $y \in \{\textsc{Exact},\allowbreak \textsc{TooBroad},\allowbreak \textsc{Missing}\}$. It first matches $\tau$ to a base node in $\mathcal{V}_{\mathrm{base}}^{(r)}$ and, if children exist, routes the failure to the best-matching child node. Recurring gaps across $\mathcal{F}^{(r)}$ are then clustered into $\mathcal{G}_{\mathrm{err}}^{(r)}$ to update the tree.

\vspace{-0.5cm}
\paragraph{HCET Evolution and Management.}
We model $\mathcal{C}^{(r)}$ as a two-tier tree of coarse \emph{Base Nodes} $\mathcal{V}_{\mathrm{base}}^{(r)}$ and specialized \emph{Child Nodes} $\mathcal{V}_{\mathrm{child}}^{(r)}$ ($\mathcal{V}^{(r)} = \mathcal{V}_{\mathrm{base}}^{(r)} \cup \mathcal{V}_{\mathrm{child}}^{(r)}$), where each node $v$ carries a capability description, a verification rule $\psi_v$, and a lifecycle state in $\{\texttt{Active}, \texttt{Maintenance}, \texttt{Retired}\}$. At $r=0$, we initialize $\mathcal{C}^{(0)}$ by decomposing the target benchmark into base nodes $\mathcal{V}_{\mathrm{base}}^{(0)}$ with $\mathcal{V}_{\mathrm{child}}^{(0)} = \varnothing$.

Given $\mathcal{G}_{\mathrm{err}}^{(r)}$, HCET updates via $\mathcal{C}^{(r+1)} = \mathrm{Evolve}(\mathcal{C}^{(r)}, \mathcal{G}_{\mathrm{err}}^{(r)})$ while maintaining a two-tier depth: (i) \textsc{Exact} matches increase the failure demand of $\hat{u}$ without altering the tree; (ii) high-demand \textsc{TooBroad} clusters branch fine-grained child nodes $\mathcal{V}_{\mathrm{child}}^{(r+1)}$ under the matched base node; and (iii) \textsc{Missing} clusters ($\hat{u}=\varnothing$) add new base nodes under the root. Newly added nodes start as \texttt{Active} with high synthesis priority. Across rounds, nodes with persistent high failure shares remain \texttt{Active}, transition to \texttt{Maintenance} with decayed priority once their failure share drops or is partially covered by child branches, and become \texttt{Retired} when failures vanish or the node is superseded. We stop generating new tasks for retired nodes and rely on the historical reservoir $\mathcal{H}^{(r)}$ to retain those capabilities.
\vspace{-0.5cm}
\paragraph{Dataset Update.}
Each round $r \ge 0$ allocates node quotas $\mathcal{Q}^{(r+1)} = \{Q_v^{(r+1)}\}$, with a total budget of $\beta |\mathcal{D}^{(0)}|$ ($\beta \in (0, 1]$). Following the lifecycle priorities above, we convert the round-$r$ failure shares into capped per-node weights and round them into integer quotas (Appendix~\ref{app:sampling_quota}). To prevent forgetting, we retain all past verified trajectories in $\mathcal{H}^{(r)} = \mathcal{H}^{(r-1)} \cup \Delta\mathcal{D}^{(r)}$ ($\mathcal{H}^{(0)} = \mathcal{D}^{(0)}$) and form:
\begin{equation}
\mathcal{D}_{\text{train}}^{(r+1)} = \Delta\mathcal{D}^{(r+1)} \cup \mathcal{H}^{(r)}, \qquad |\Delta\mathcal{D}^{(r+1)}| = \beta |\mathcal{D}^{(0)}|.
\label{eq:mixture}
\end{equation}

\subsection{Task Synthesis via World Simulation}
\label{sec:materialization}

Guided by $\mathcal{Q}^{(r+1)}$, we turn capability nodes into concrete tool environments and multi-hop tasks via four steps, with all modules except source sampling instantiated by an LLM.
\vspace{-0.5cm}
\paragraph{Source Data Sampling.}
Each episode samples a capability node $v$, an anchor server $M_{\mathrm{anc}} \in \mathcal{M}$, companion servers $\mathcal{M}_{\mathrm{comp}} \subset \mathcal{M}$, and a persona $p \in \mathcal{P}$. At $r=0$, nodes and servers are sampled uniformly to build $\mathcal{D}^{(0)}$; in subsequent rounds, $v$ follows $\mathcal{Q}^{(r+1)}$, while $M_{\mathrm{anc}}$ is drawn via inverse-frequency decay over prior usage and paired with compatible $\mathcal{M}_{\mathrm{comp}}$ without replacement (Appendix~\ref{app:sampling_quota}).
\vspace{-0.5cm}
\paragraph{Entity World Construction.}
Conditioned on $(v, M_{\mathrm{anc}}, \mathcal{M}_{\mathrm{comp}}, p)$, the World Constructor generates an \emph{Entity World} $W_0$ comprising a short domain background and a set of entities, each with a unique ID, type, and ground-truth attributes serving as a shared factual reference for subsequent tool calls.
\vspace{-0.7cm}
\paragraph{World Exploration and Observation Simulation.}
Starting from a seed entity in $W_0$, the World Explorer performs sequential tool calls based on the accumulated context to gather evidence. For each call, the World Simulator generates a candidate response conditioned on the tool schema, $W_0$, and prior observations in cache $\mathcal{L}$. A verifier then checks the candidate against related cached observations to identify conflicting fields and their corrected values; any conflicting response is revised before being stored in $\mathcal{L}$.
\vspace{-0.5cm}
\paragraph{Task Composition.}
From the gathered evidence, the World Explorer selects a connected subset of observations to compose a multi-hop task $(Q, A^*, E^*)$, consisting of a user question $Q$, a reference answer $A^*$, and supporting evidence $E^*$.

\subsection{Trajectory Rollout and Policy Training}
\label{sec:training}

\paragraph{Cache-Assisted Rollout and Filtering.}
Given a task $Q$, a teacher LLM (Task Solver) interacts with the World Simulator to generate a multi-turn trajectory $\tau$ and final answer $\hat{A}$. For each tool call, the simulator first looks up $\mathcal{L}$: if the call has already been recorded (\emph{Cache Hit}), it returns the cached output directly; otherwise (\emph{Cache Miss}), it simulates a new response from $W_0$ and $\mathcal{L}$ and runs the same consistency check. Finally, an LLM-based Result Judger keeps $\tau$ in $\Delta\mathcal{D}^{(r+1)}$ only if all tool calls succeed, the verification rule $\psi_v$ holds, and $\hat{A}$ is correct.
\vspace{-0.5cm}
\paragraph{Supervised Fine-Tuning.}
Once every non-retired node reaches its quota in $\mathcal{Q}^{(r+1)}$, we combine $\Delta\mathcal{D}^{(r+1)}$ with the historical reservoir $\mathcal{H}^{(r)}$ via Eq.~\eqref{eq:mixture} to form $\mathcal{D}_{\text{train}}^{(r+1)}$. Each trajectory is formatted with the same chat and tool-calling template used at inference. We then fine-tune the policy on $\mathcal{D}_{\text{train}}^{(r+1)}$ by computing the SFT loss only on assistant turns (masking out user prompts and tool observations), obtaining the updated policy $\pi_{\theta}^{(r+1)}$ for the next round.

%% file: sections/experiments.tex
\begin{table*}[t]
\centering
\caption{\textbf{Main results on agentic tool-use benchmarks.} 
Models are grouped by parameter scale. Our models (\textbf{EvoSynth-8B}) are trained from Qwen3-8B. \textbf{Bold} and \underline{underlined} values indicate the best and second-best scores (\%) among 8B--14B agentic training methods.}

\label{tab:main_results}
\small
\setlength{\tabcolsep}{3.8pt}
\renewcommand{\arraystretch}{1.12}
\begin{tabular}{@{}lcccccccc@{}}
\toprule
\multirow{2.5}{*}{\textbf{Model}} & \multicolumn{5}{c}{\textbf{MCP-Universe}} & \textbf{MCP-Atlas} & \textbf{Claw-Eval} & \textbf{Toolathlon} \\
\cmidrule(lr){2-6} \cmidrule(lr){7-7} \cmidrule(lr){8-8} \cmidrule(l){9-9}
 & \textbf{Loc.} & \textbf{Finance} & \textbf{Repo.} & \textbf{Search} & \textbf{Avg. Acc} & \textbf{Pass@75} & \textbf{Avg. Score} & \textbf{Avg. Acc} \\
\midrule
\multicolumn{9}{c}{\textbf{\textit{Open-Source Foundation Models (8B--235B)}}} \\
\midrule
\modelwithlogo{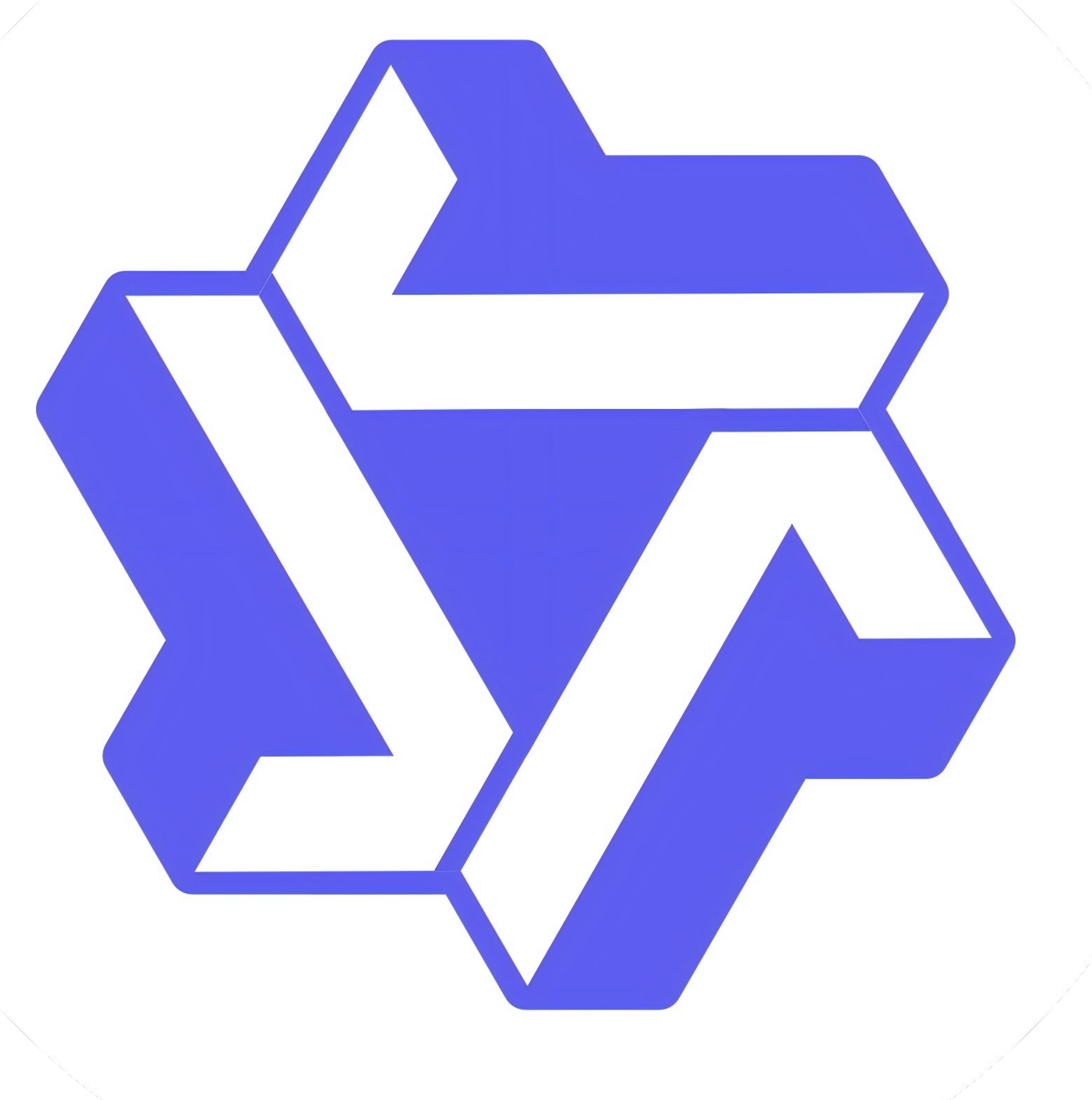}{Qwen3-8B}  & 17.14 & 15.00 & 3.57 & 4.00 & 9.80 & 14.60 & 38.36 & 0.99 \\
\modelwithlogo{figures/icon/autoforge}{Qwen3-32B} & 20.00 & 35.00 & 3.57 & 4.00 & 15.69 & 22.63 & 39.54 & 0.93 \\
\modelwithlogo{figures/icon/autoforge}{Qwen3-235B-A22B} & 31.43 & 37.50 & 14.29 & 12.00 & 23.53 & 33.58 & 46.93 & 9.26 \\
\modelwithlogo{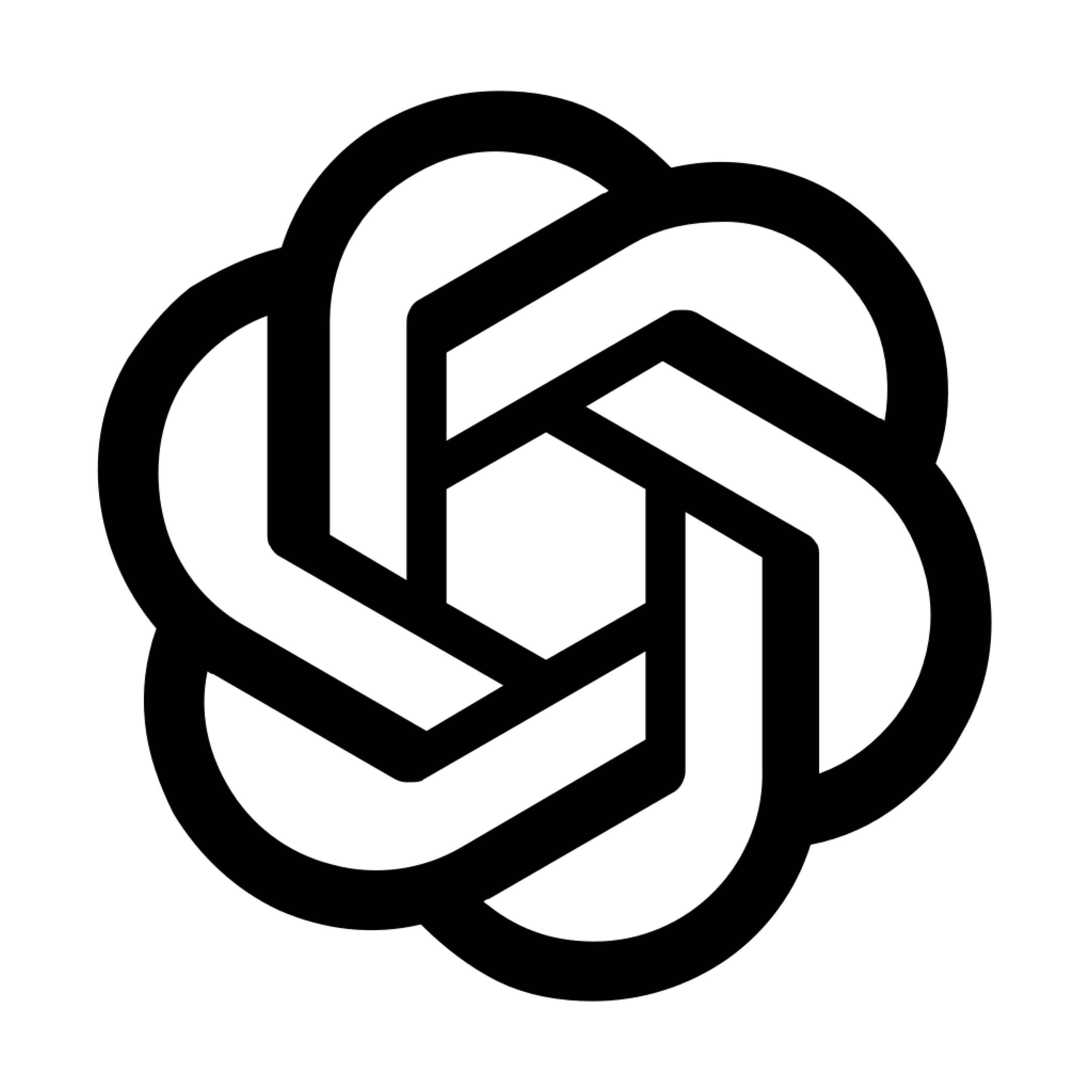}{GPT-OSS-120B} & 25.71 & 62.50 & 14.29 & 26.00 & 33.33 & 34.31 & 49.25 & 6.90 \\
\modelwithlogo{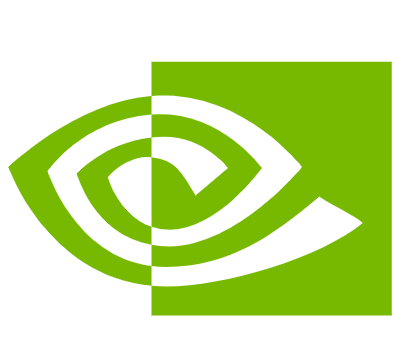}{Nemotron-3-Super} & 37.14 & 47.50 & 25.00 & 34.00 & 36.60 & 51.82 & 53.80 & 13.90 \\
\midrule
\multicolumn{9}{c}{\textbf{\textit{Open-Source Agentic Training Methods (8B--14B)}}} \\
\midrule
\modelwithlogo{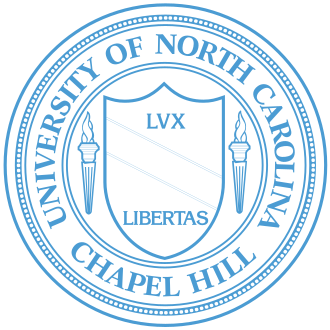}{AWM-8B} & 14.29 & 25.00 & \underline{10.71} & 12.00 & 15.69 & 14.06 & 36.40 & 1.85 \\
\modelwithlogo{figures/icon/AWM}{AWM-14B} & 22.86 & 45.00 & \underline{10.71} & 6.00 & 20.91 & 14.60 & 37.59 & 2.78 \\
\modelwithlogo{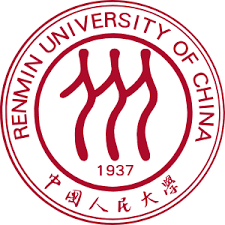}{EnvScaler-8B} & 20.00 & 32.50 & 3.57 & 6.00 & 15.69 & 21.90 & 40.55 & \underline{3.70} \\
\modelwithlogo{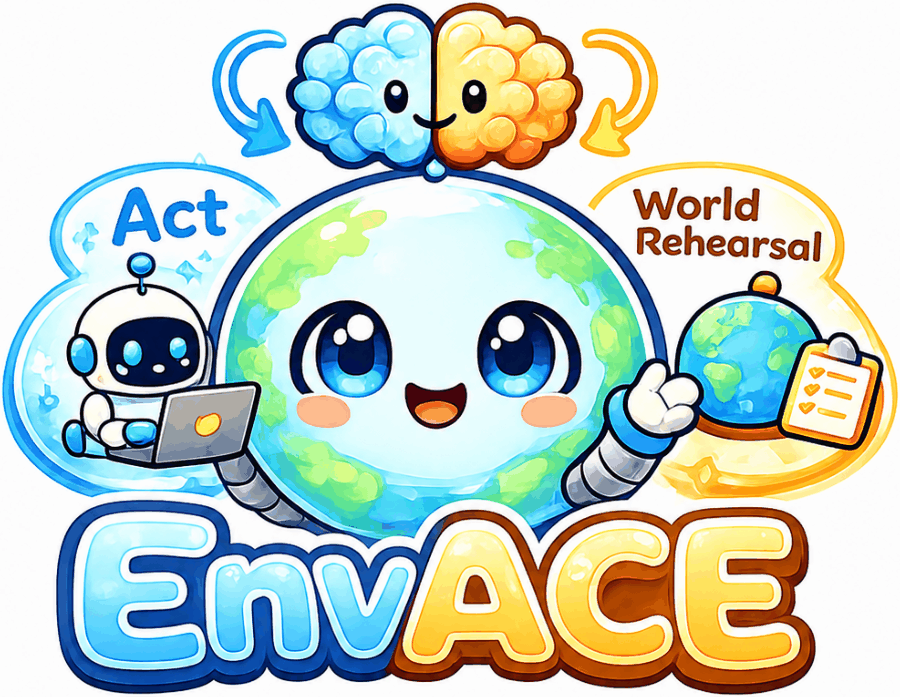}{EnvACE-8B} & 17.14 & 20.00 & 7.14 & 8.00 & 13.07 & 16.06 & 42.99 & 2.78 \\
\modelwithlogo{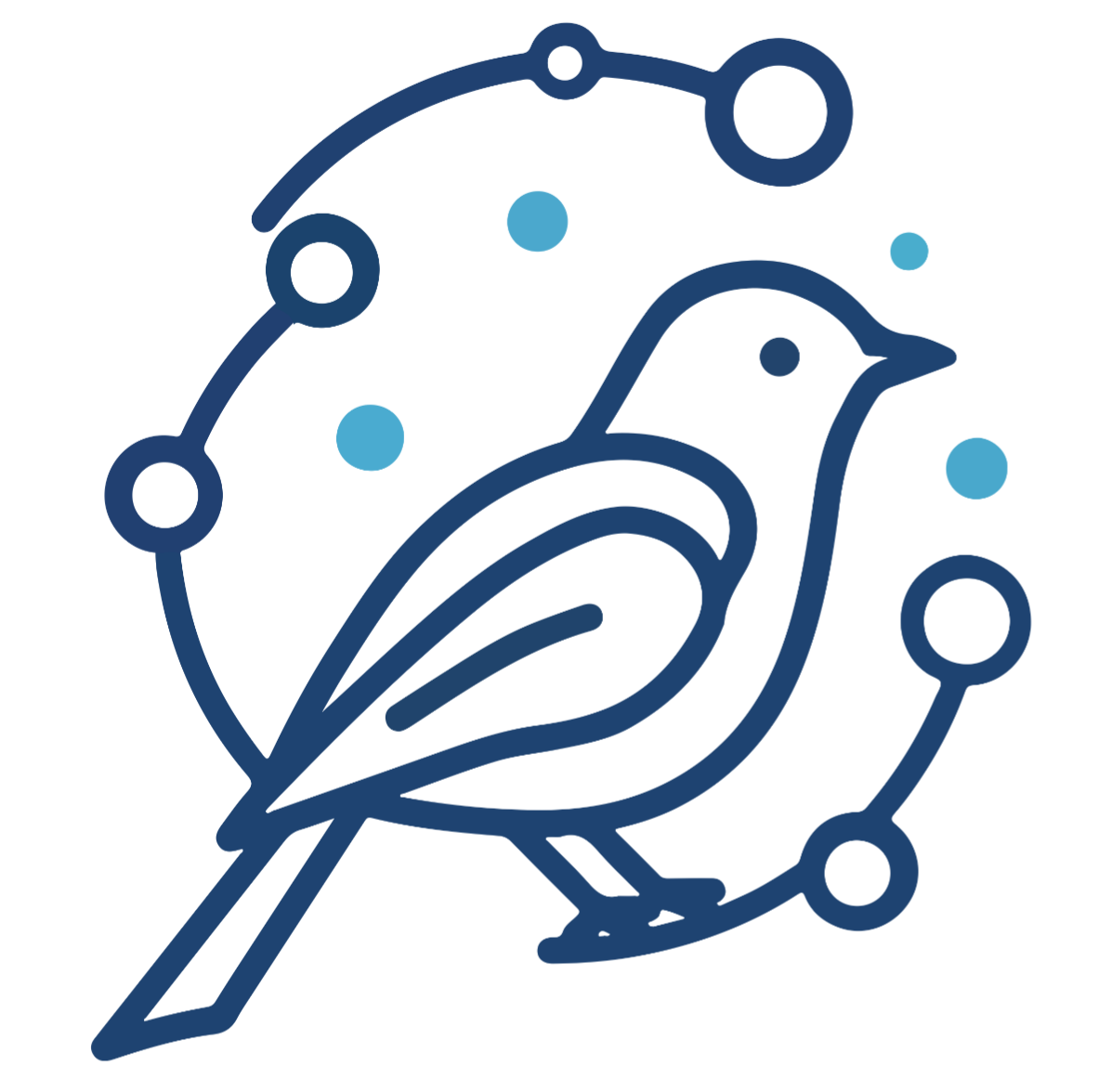}{EnvFactory-8B} & \underline{28.57} & 32.50 & \underline{10.71} & 8.00 & 19.61 & 21.77 & 43.19 & 0.93 \\
\modelwithlogo{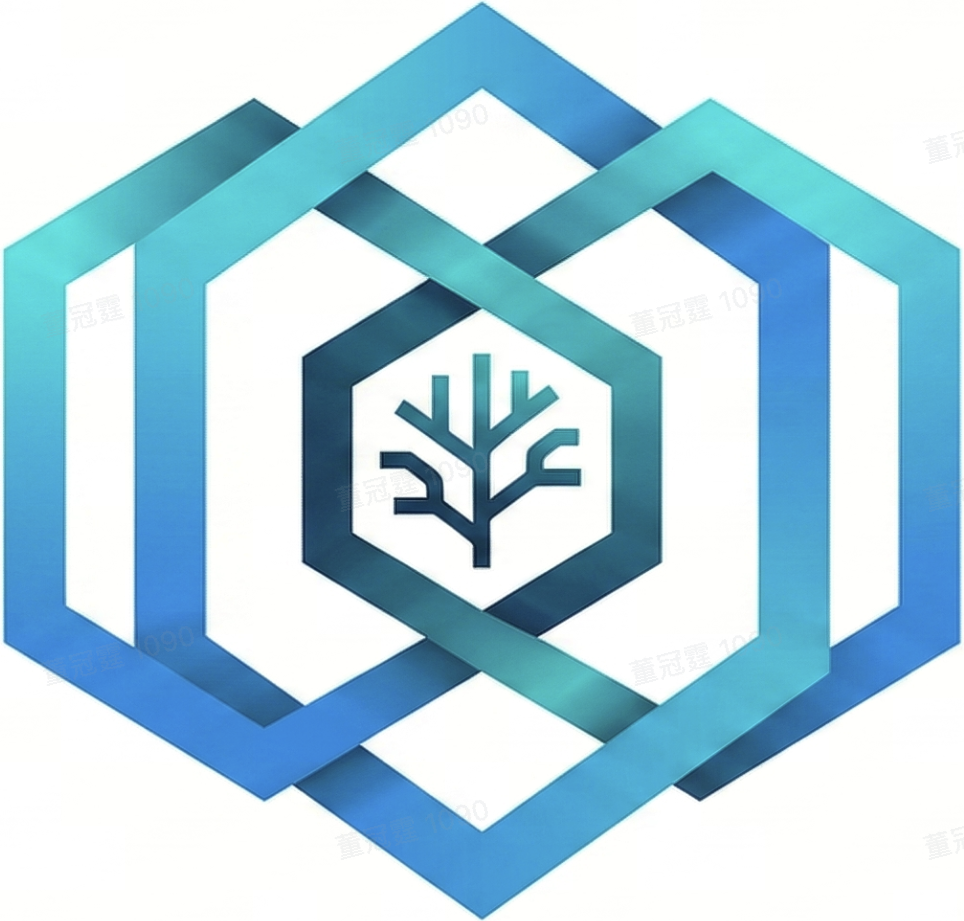}{AgentWorld-8B} & 22.86 & \underline{57.50} & \underline{10.71} & 18.00 & 28.10 & 20.44 & 43.19 & 2.78 \\
\midrule
\multicolumn{9}{c}{\textbf{\textit{Target Benchmark: MCP-Universe}}} \\
\midrule
\rowcolor{gray!12} \modelwithlogo{figures/icon/evosynth}{\textbf{EvoSynth-8B (Univ.)}} & \textbf{31.43} & \textbf{65.00} & \textbf{14.29} & \textbf{30.00} & \textbf{36.60} & \underline{34.31} & \underline{55.60} & \textbf{6.90} \\
\midrule
\multicolumn{9}{c}{\textbf{\textit{Target Benchmark: MCP-Atlas}}} \\
\midrule
\rowcolor{gray!12} \modelwithlogo{figures/icon/evosynth}{\textbf{EvoSynth-8B (Atlas)}} & 22.86 & 50.00 & \textbf{14.29} & \underline{26.00} & \underline{29.41} & \textbf{48.91} & \textbf{57.38} & \textbf{6.90} \\
\bottomrule
\end{tabular}
\vspace{-0.2cm}
\end{table*}

\vspace{-2mm}
\section{Experiments}

\noindent\textbf{Implementation Details.} We use Qwen3-8B~\citep{yang2025qwen3} as our base model. All LLM-based components in the task-construction pipeline, including capability diagnosis, task synthesis, trajectory rollout, and trajectory verification, use DeepSeek-V4-Pro. Qwen3-8B is used only as the policy model for supervised fine-tuning and evaluation. We train two separate \textsc{EvoSynth}-8B models by running capability extraction and failure diagnosis over the task set of MCP-Universe or MCP-Atlas, using only failed trajectories without reference answers or diagnostic feedback to guide synthesis over $\mathcal{M}$. Each model is evaluated in-domain on its target benchmark and tested zero-shot on the remaining three unseen benchmarks. During evaluation, we enforce a 128K token context window, truncating and terminating any trajectory that exceeds this limit. Synthesis cost analysis is provided in Appendix~\ref{app:synthesis_cost}.

\noindent\textbf{Benchmarks.} We evaluate \textsc{EvoSynth} on four agentic tool-use benchmarks: MCP-Universe~\citep{luo2025mcp} for domain-specific multi-tool tasks, MCP-Atlas~\citep{bandi2026mcp} for tool discovery and cross-server coordination with distractor toolsets, Claw-Eval~\citep{ye2026claw} for general agentic tool-calling robustness, and Toolathlon~\citep{li2025toolathlon} for long-horizon workflow execution across real-world applications. For each target-evolved model (on MCP-Universe or MCP-Atlas), the remaining three suites serve as \textbf{out-of-domain (OOD) benchmarks}---meaning their tasks, tool schemas, and pass/fail outcomes are never accessed during capability extraction or failure diagnosis, and are used strictly for zero-shot evaluation.

\noindent\textbf{Baselines.} We compare \textsc{EvoSynth} against open-source foundation models across scales, including Qwen3 (8B, 32B, and 235B-A22B)~\citep{yang2025qwen3}, GPT-OSS-120B~\citep{agarwal2025gpt}, and Nemotron-3-Super~\citep{blakeman2025nvidia}. We also evaluate five specialized agentic baselines spanning three environment-scaling paradigms. For executable environment synthesis, AWM (8B, 14B)~\citep{wang2026awm} trains agents via RL in SQLite-backed MCP environments, while EnvScaler-8B~\citep{song2026envscaler} and EnvFactory-8B~\citep{xu2026envfactory} programmatically build and verify executable tool environments. For execution-free simulation, EnvACE-8B~\citep{xu2026envace} internalizes environment dynamics by alternating tool actions and simulated responses within a shared policy. For iterative scaling, AgentWorld-8B~\citep{dong2026agent} diagnoses failures to expand tasks on weak database-backed environments. All baselines are evaluated end-to-end using their official released checkpoints.

\begin{figure}[t]
    \centering
    \resizebox{0.9\linewidth}{!}{%
    \begin{minipage}{\linewidth}
        \centering
        \begin{minipage}[c]{0.48\linewidth}
            \centering
            \includegraphics[width=\linewidth]{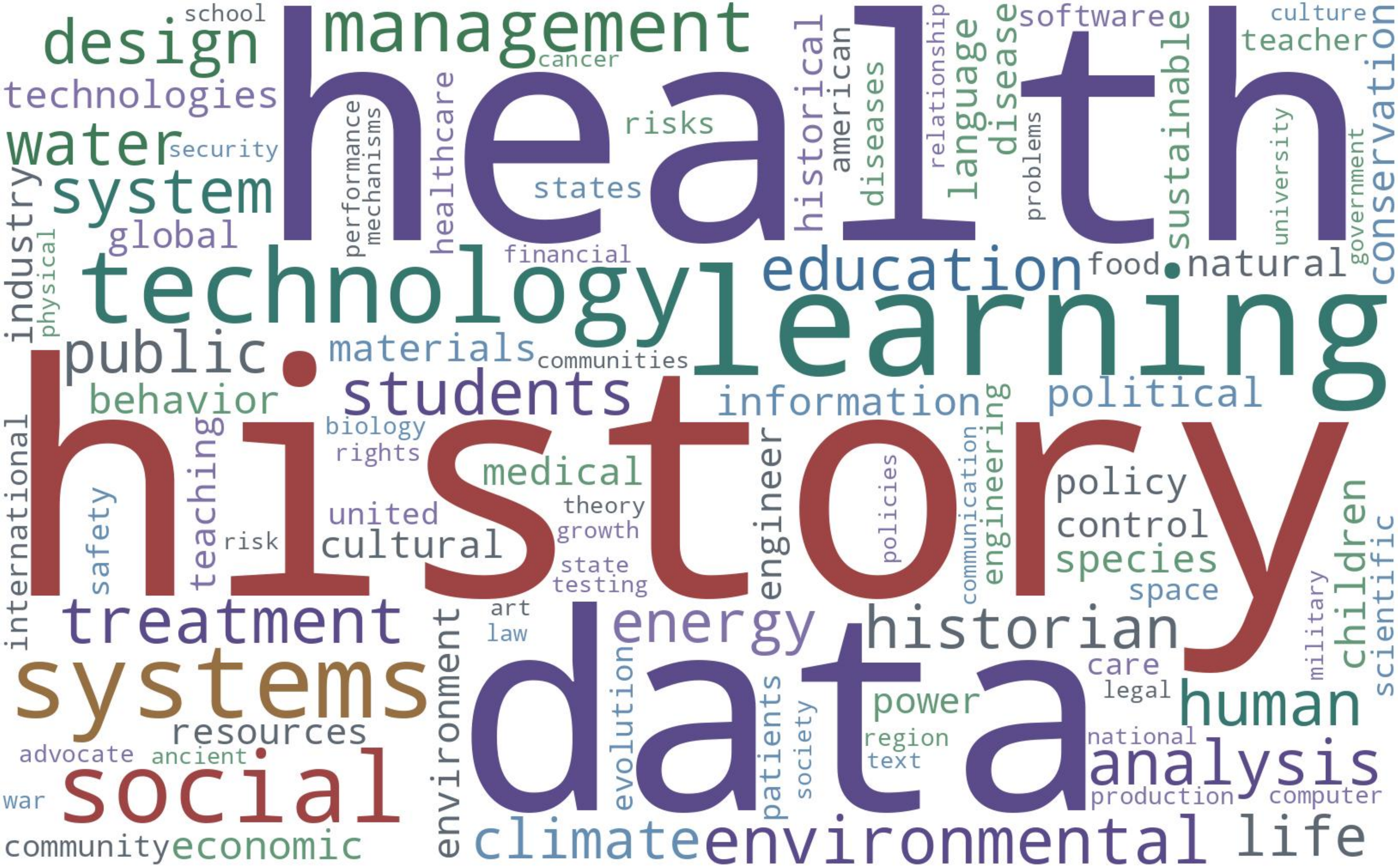}
            \small (a) Persona Diversity
        \end{minipage}\hfill
        \begin{minipage}[c]{0.48\linewidth}
            \centering
            \includegraphics[width=\linewidth]{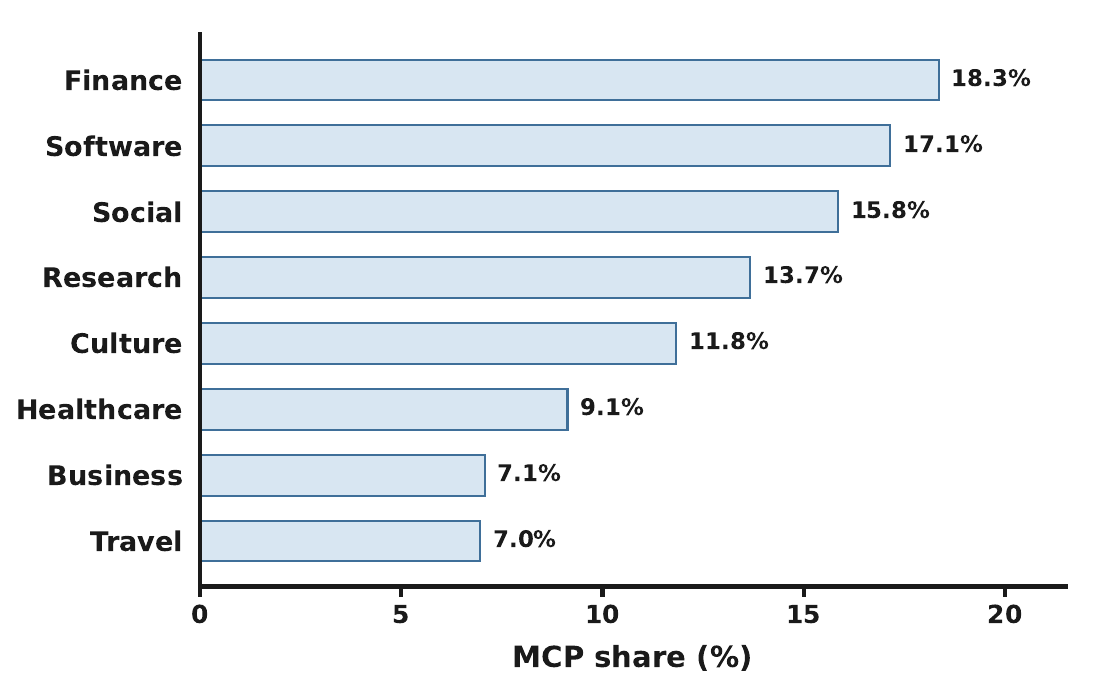}
            \small (b) MCP Domain Distribution
        \end{minipage}\\[6pt]
        \begin{minipage}[c]{0.48\linewidth}
            \centering
            \includegraphics[width=\linewidth]{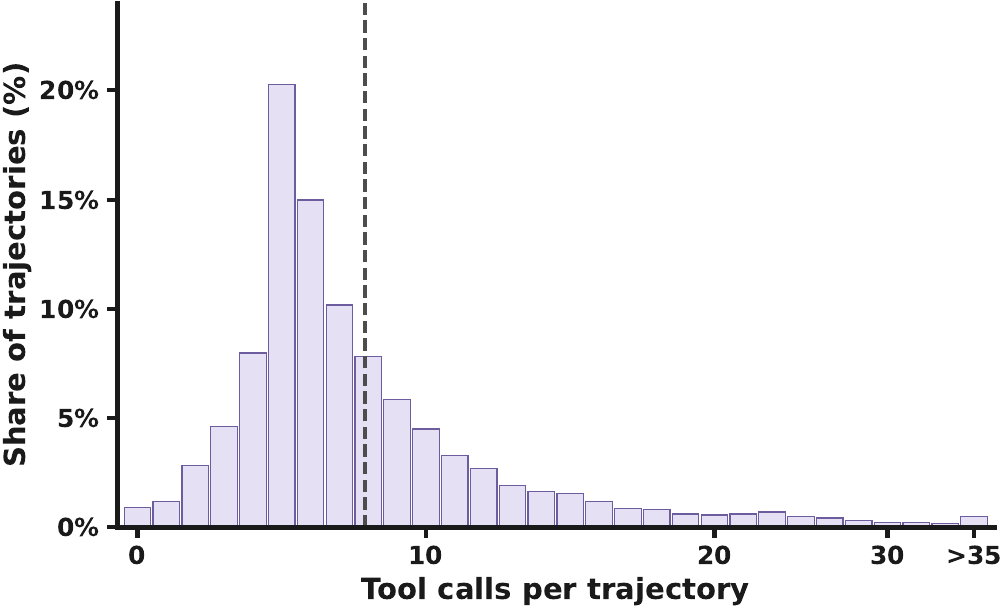}
            \small (c) Tool Call Count Distribution
        \end{minipage}\hfill
        \begin{minipage}[c]{0.48\linewidth}
            \centering
            \includegraphics[width=\linewidth]{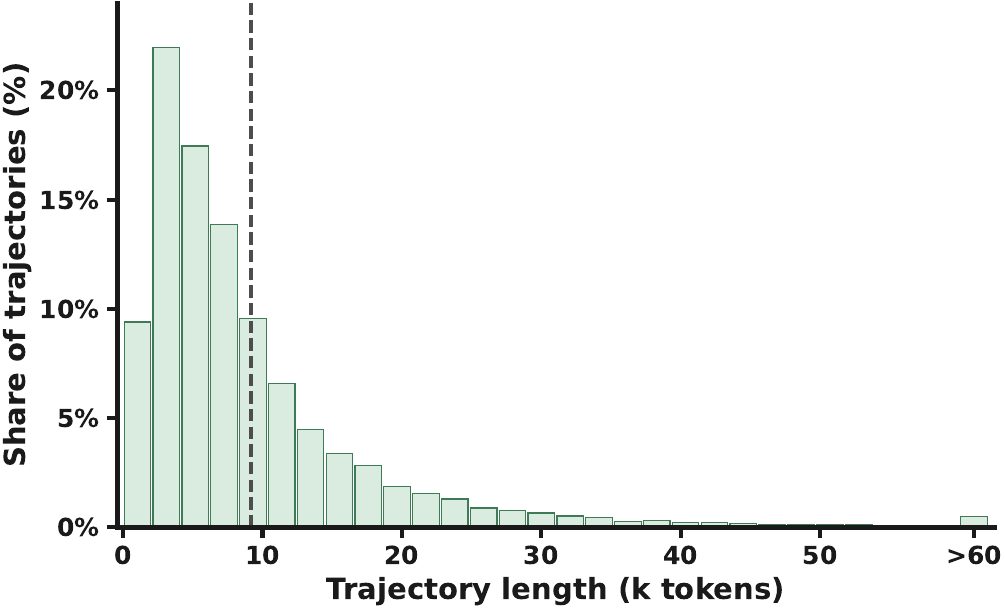}
            \small (d) Trajectory Length Distribution
        \end{minipage}
    \end{minipage}%
    }
    \caption{Statistical distributions of the synthesized dataset: (a) semantic diversity of sampled personas, (b) distribution of the MCP servers, (c) distribution of tool calls per trajectory, and (d) token length distribution of verified trajectories.}
    \vspace{-0.5cm}
    \label{fig:dataset_stats}
\end{figure}

\subsection{Main Results}
\label{sec:main-results}

Table~\ref{tab:main_results} reports the results on MCP-Universe, MCP-Atlas, Claw-Eval, and Toolathlon, averaged over three runs under a unified 128k context budget. Four main findings emerge.
\ding{182}~\textsc{EvoSynth}-8B outperforms all 8B--14B agentic training baselines across all four benchmarks, reaching up to 36.60\% on MCP-Universe, 48.91\% on MCP-Atlas, 57.38\% on Claw-Eval, and 6.90\% on Toolathlon.
\ding{183}~Compared with the Qwen3-8B backbone, \textsc{EvoSynth}-8B yields consistent gains across the suite, improving by +26.80 points on MCP-Universe (from 9.80\%), +34.31 on MCP-Atlas (from 14.60\%), +19.02 on Claw-Eval (from 38.36\%), and +5.91 on Toolathlon (from 0.99\%).
\ding{184}~Evolving toward a single target benchmark generalizes well to unseen benchmarks: the MCP-Universe-targeted model achieves 34.31\% on MCP-Atlas, 55.60\% on Claw-Eval, and 6.90\% on Toolathlon, while the MCP-Atlas-targeted model reaches 29.41\% on MCP-Universe, 57.38\% on Claw-Eval, and 6.90\% on Toolathlon---both outperforming all 8B--14B baselines on every benchmark.
\ding{185}~Even with an 8B backbone, \textsc{EvoSynth}-8B (Univ.) narrows the gap to large-scale foundation models, surpassing Qwen3-235B-A22B on three of four benchmarks and matching or exceeding GPT-OSS-120B across all four benchmarks, while matching Nemotron-3-Super on MCP-Universe (36.60\%) and surpassing it on Claw-Eval (55.60\% vs.\ 53.80\%).

\begin{figure*}[t]
  \centering
  \resizebox{0.84\textwidth}{!}{%
  \begin{minipage}{\textwidth}
    \centering
    \begin{minipage}[t]{0.435\linewidth}
      \centering
      \includegraphics[width=\linewidth]{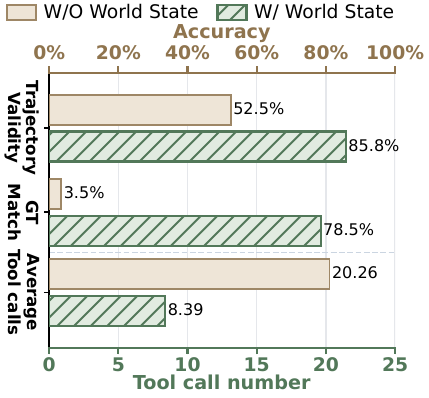}
      \par\vspace{2pt}{\small (a) World Simulator Ablation}
    \end{minipage}\hfill
    \begin{minipage}[t]{0.535\linewidth}
      \centering
      \includegraphics[width=\linewidth]{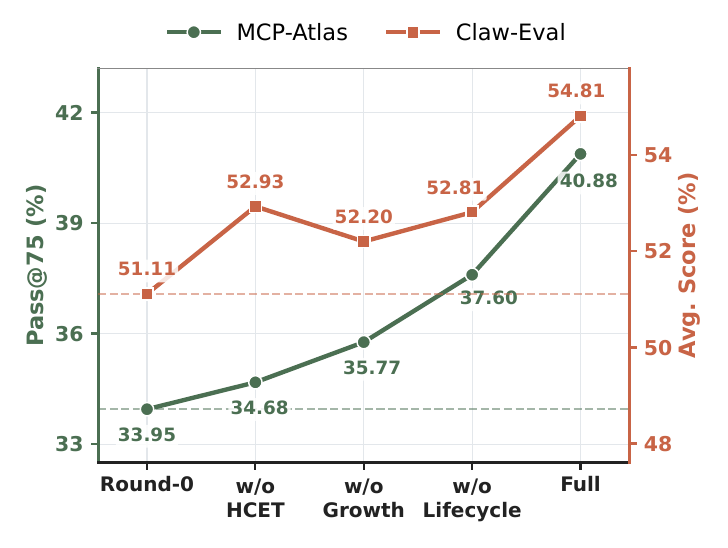}
      \par\vspace{2pt}{\small (b) HCET Component Ablation}
    \end{minipage}
  \end{minipage}%
  }
  \caption{Ablation studies of \textsc{EvoSynth}'s core modules.
  \textbf{(a)} Synthesis validity, ground-truth match rate, and average tool calls of the World Simulator with and without World State ($W_0$ and $\mathcal{L}$).
  \textbf{(b)} Pass@75 on MCP-Atlas and average score on Claw-Eval after one evolution round across HCET component ablations.}
  \vspace{-0.4cm}
  \label{fig:ablation_1}
\end{figure*}

\subsection{Ablation Studies}
\label{sec:ablation}

\noindent\textbf{World Simulator Ablation.} To evaluate our World Simulator, we fix the constructed tasks and ablate conditioning on the World State ($W_0$ and $\mathcal{L}$) during rollout, where removing both generates each tool response from the tool schema and arguments alone. Figure~\ref{fig:ablation_1}(a) presents the synthesis pass rates and tool-call statistics under these configurations, revealing two clear trends:
\ding{182}~\textbf{Shared world state preserves synthesis quality.} Removing World State drops the trajectory pass rate (85.8\%$\rightarrow$52.5\%) and crashes the ground-truth answer match rate from 78.5\% down to 3.5\%. Generating tool outputs from arguments alone breaks the multi-hop evidence chain, preventing the agent from reaching the reference answer or executing the intended tool-use behaviors.
\ding{183}~\textbf{Cross-tool consistency prevents redundant exploration.} Disabling World State more than doubles the average number of tool calls per trajectory (8.39$\rightarrow$20.26), as conflicting responses across steps force the agent into repeated retries and unnecessary exploration.

\noindent\textbf{HCET Component Ablation.} We ablate HCET on the Round-1 evolution of \textsc{EvoSynth}-8B
(Atlas) under the same 25\% data budget, comparing three variants in Table~\ref{tab:ablation-hcet}: 
adds 25\% trajectories uniformly without diagnostic feedback; \emph{w/o Branching} applies failure-based quotas to base nodes only without spawning child nodes; and \emph{Uniform Quota} grows child nodes from feedback but splits the budget evenly across all nodes.
\ding{182}~\textbf{Feedback-guided synthesis beats uniform data expansion.} Without diagnosis (\emph{w/o HCET}), MCP-Atlas reaches only 34.68\% (barely above Round-0's 33.95\%) and unseen Claw-Eval reaches 52.93\% (from 51.11\%), whereas \emph{Full} reaches 40.88\% and 54.81\%. Under the same budget, targeting diagnosed weaknesses outperforms uniform data expansion on both the target benchmark and unseen tasks. \ding{183}~\textbf{Child-node branching is needed beyond base-node reweighting.} Keeping failure-based quotas on
base nodes without branching (\emph{w/o Branching}) drops MCP-Atlas from 40.88\% to 35.77\%, showing that coarse base archetypes alone cannot resolve recurring fine-grained failures.
\ding{184}~\textbf{Lifecycle-based quotas outperform uniform allocation.} Growing child nodes but assigning
equal quota to every node (\emph{Uniform Quota}) lowers MCP-Atlas from 40.88\% to 37.60\%, as part of the fixed
budget is spent on nodes the model already solves well.

\subsection{Analysis}
\label{sec:analysis}

\paragraph{Dataset Statistics.}
Figure~\ref{fig:dataset_stats} summarizes the MCP tool pool and synthesized training dataset. The MCP pool $\mathcal{M}$ spans 8 domains, 535 servers, and 3,592 tools, paired with 20,000 personas from Persona Hub~\citep{ge2024scaling}. We synthesize 5,000 trajectories in the initial round ($\mathcal{D}^{(0)}$), followed by two evolution rounds adding 1,250 trajectories each ($\Delta\mathcal{D}^{(1)}$ and $\Delta\mathcal{D}^{(2)}$, with $\beta = 0.25$), for a total of 7,500 trajectories. Across the dataset, trajectories average 8.39 tool calls and 3.84 distinct tools, reflecting multi-hop tool use across servers. To ensure that the synthesized data does not leak evaluation tasks, we check it against MCP-Atlas and MCP-Universe for verbatim copying (13-gram overlap) and near-duplicate phrasing (ROUGE-L F1). Across both benchmarks, we find 0.0\% 13-gram overlap on prompts and answers, with a maximum per-task ROUGE-L F1 below 0.37 (mean 0.19 and 0.17, respectively). Exact tool-name overlap on MCP-Atlas is also low at 2.8\% (84 of 3,020 called tools). Together, these results indicate that HCET guides synthesis through abstract capability patterns rather than reproducing specific task structures or toolsets.
\begin{figure*}[!htbp]
  \centering
  \resizebox{0.9\textwidth}{!}{%
  \begin{minipage}{\textwidth}
    \centering
    \begin{minipage}[t]{0.485\linewidth}
      \centering
      \IfFileExists{figures/evidence_hit_acc.pdf}{%
        \includegraphics[width=\linewidth]{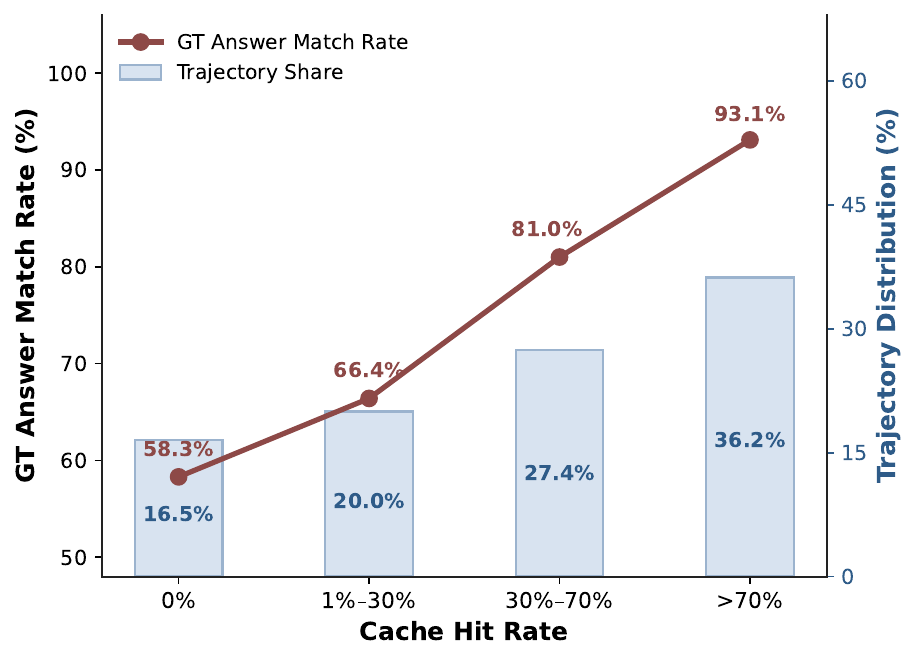}%
      }{\fbox{\parbox[c][4.2cm][c]{0.94\linewidth}{\centering \texttt{figures/evidence_hit_acc.pdf}}}}
      \par\vspace{2pt}{\small (a) Observation Cache Reuse}
    \end{minipage}\hfill
    \begin{minipage}[t]{0.485\linewidth}
      \centering
      \IfFileExists{figures/simulator_consistency.pdf}{%
        \includegraphics[width=\linewidth]{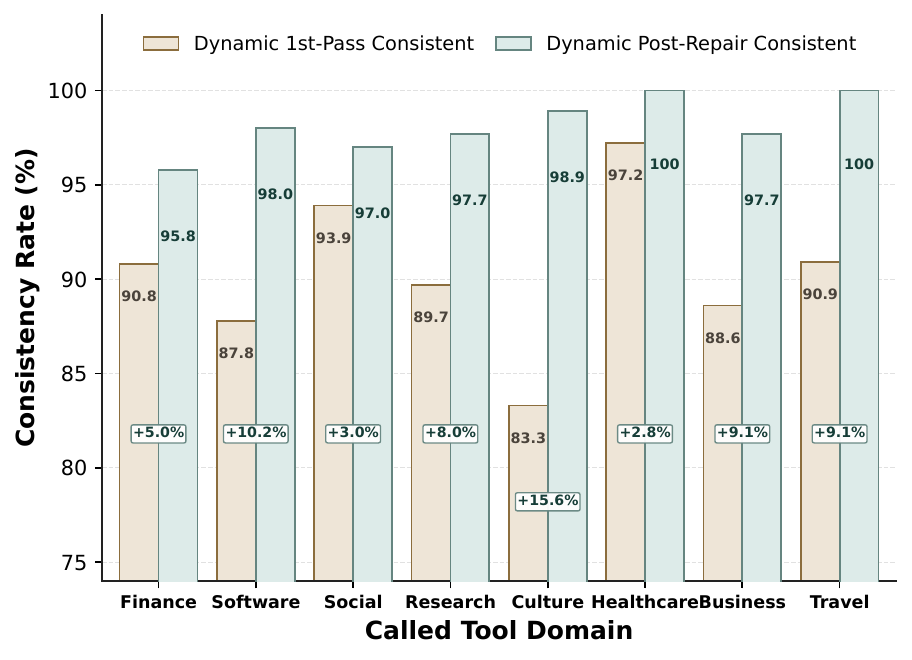}%
      }{\fbox{\parbox[c][4.2cm][c]{0.94\linewidth}{\centering \texttt{figures/simulator_consistency.pdf}}}}
      \par\vspace{2pt}{\small (b) Cross-Tool Consistency}
    \end{minipage}
  \end{minipage}%
  }
  \caption{Analysis of the World Simulator.
  \textbf{(a)} Trajectory distribution and ground-truth answer match rate by cache hit rate.
  \textbf{(b)} Consistency of cache-miss calls before and after revision across the eight domains.}
  \vspace{-0.55cm}
  \label{fig:materializer-analysis}
\end{figure*}
\vspace{-0.5cm}
\paragraph{Observation Cache Analysis.}
Figure~\ref{fig:materializer-analysis}(a) examines how answer accuracy varies with the fraction of reference evidence calls served from $\mathcal{L}$.
\ding{182}~\textbf{Cache hits directly improve answer accuracy.} As the evidence cache hit rate rises across 0\%, 1\%--30\%, 30\%--70\%, and $>70\%$, the ground-truth answer match rate increases monotonically from 58.3\% to 66.4\%, 81.0\%, and 93.1\% ($+34.8$ points overall). Reusing cached observations from $\mathcal{L}$ preserves exact entity IDs and intermediate values along the evidence chain.
\ding{183}~\textbf{Simulation remains reliable on cache misses.} Overall, 83.5\% of trajectories hit at least one cached evidence entry (36.2\% in $>70\%$, 27.4\% in 30\%--70\%, and 20.0\% in 1\%--30\%). Even when an agent deviates completely from the reference calls (0\% cache hit, 16.5\% of trajectories), the World Simulator still reaches a 58.3\% match rate (vs.\ 3.5\% without $W_0$ and $\mathcal{L}$). Conditioning unseen calls on $W_0$ and $\mathcal{L}$ keeps tasks solvable even without cache hits.

\begin{figure*}[t]
  \centering
  \IfFileExists{figures/case_study.pdf}{%
    \includegraphics[width=0.98\linewidth]{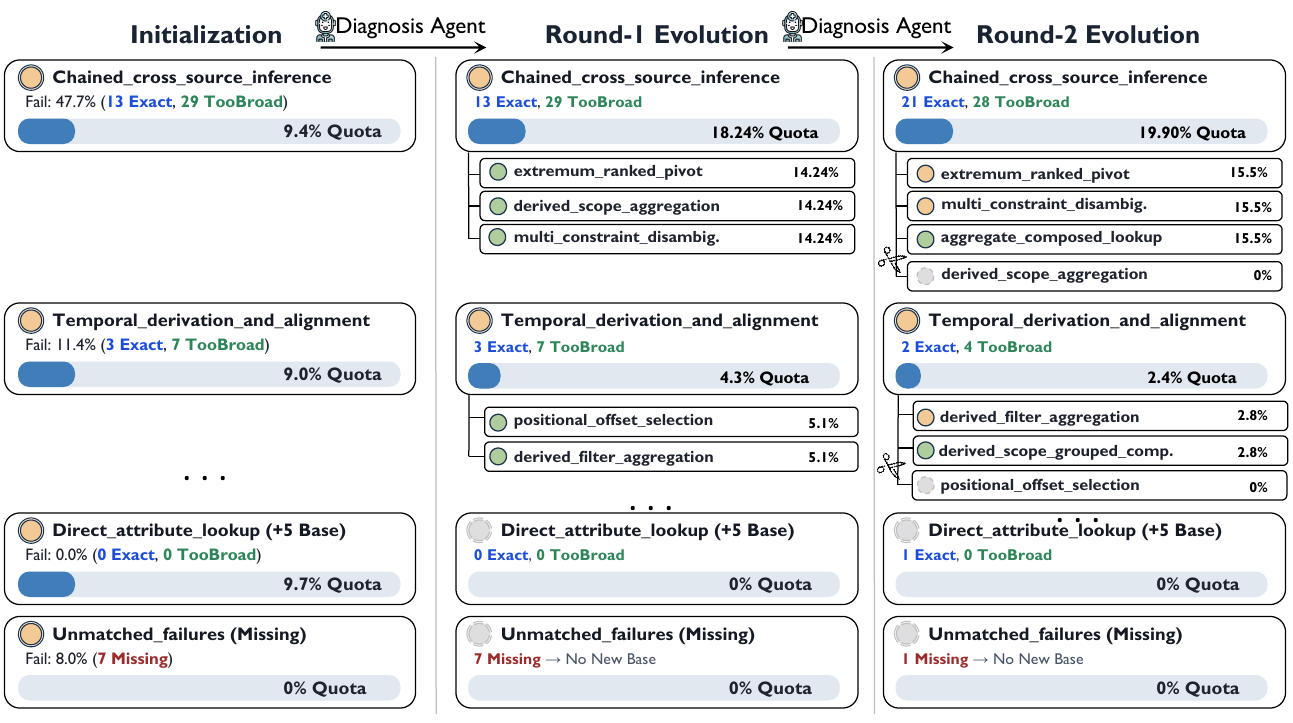}%
  }{\fbox{\parbox[c][4.6cm][c]{0.94\linewidth}{\centering \texttt{figures/case_study.pdf}}}}
  \caption{Case study of HCET evolution and quota reallocation on MCP-Atlas. From left to right, the figure tracks base archetypes, diagnosed failures (\textsc{Exact}, \textsc{TooBroad}, \textsc{Missing}), lifecycle states (\texttt{Active}, \texttt{Maintenance}, \texttt{Retired}), and quota shares from initialization through two evolution rounds. Across rounds, the Diagnosis Agent retires mastered archetypes, branches recurring \textsc{TooBroad} errors into child nodes, and concentrates synthesis quotas on remaining failures.}
  \vspace{-0.5cm}
  \label{fig:case-study}
\end{figure*}

\begin{table}[h]
    \centering
    \footnotesize
    \setlength{\tabcolsep}{1.8pt}
    \caption{Performance evolution across rounds on in-domain (shaded) and unseen benchmarks.}
    \label{tab:evolution-ood}
    \begin{tabular}{@{}lcccc@{}}
    \toprule
    \textbf{Round} & \textbf{MCP-Univ.} & \textbf{MCP-Atlas} & \textbf{Claw-Eval} & \textbf{Toolathlon} \\
    \midrule
    \multicolumn{5}{@{}l}{\textit{EvoSynth-8B (Univ.)}} \\
    Round-0 & \cellcolor{gray!12}29.41 & 29.31 & 46.20 & 6.90 \\
    Round-1 & \cellcolor{gray!12}33.99 & 32.12 & 49.39 & 6.90 \\
    Round-2 & \cellcolor{gray!12}36.60 & 34.31 & 55.60 &6.90 \\
    \midrule
    \multicolumn{5}{@{}l}{\textit{EvoSynth-8B (Atlas)}} \\
    Round-0 & 27.81 & \cellcolor{gray!12}33.95 & 51.11 & 5.82\\
    Round-1 & 28.10 & \cellcolor{gray!12}40.88 & 54.81 & 6.90 \\
    Round-2 & 29.41 & \cellcolor{gray!12}48.91 & 57.38& 6.90 \\
    \bottomrule
    \end{tabular}
\vspace{-0.5cm}
\end{table}
\paragraph{World Simulator Reliability.}
To test whether cache-miss calls remain consistent with prior observations, Figure~\ref{fig:materializer-analysis}(b) evaluates the World Simulator across all eight domains. Whenever a new call shares entity or argument with prior observations (80.9\% of cache-miss calls), it is checked against the tool schema and four consistency criteria: direct attribute identity, derived arithmetic and ratio identities, summary--detail alignment, and scope compatibility. Failed calls undergo up to three revisions using the verifier's conflict feedback.
\ding{182}~\textbf{The simulator achieves high first-pass consistency.} Before revision, 89.7\% of new calls pass both schema and cross-tool checks on the first try, ranging from 83.3\% in \emph{Culture \& Lifestyle} and 87.8\% in \emph{Software} to 93.9\% in \emph{News \& Social} and 97.2\% in \emph{Healthcare}. Conditioning on $W_0$ and $\mathcal{L}$ avoids most contradictions before any revision.
\ding{183}~\textbf{Consistency revision resolves most conflicts.} Revision fixes 80.6\% of initial violations and raises consistency by $+8.3$ points to 98.0\% overall (95.8\%--100.0\% across domains). Gains are largest in domains with complex structured outputs: \emph{Culture \& Lifestyle} ($+15.6$ to 98.9\%), \emph{Software} ($+10.2$ to 98.0\%), \emph{Maps \& Travel} ($+9.1$ to 100.0\%), and \emph{Business} ($+9.1$ to 97.7\%). Combined with cache hits, 99.0\% of all rollout steps return consistent tool responses. We also manually checked 100 randomly sampled trajectories, and our results closely agreed with the verifier's consistency checks.
\vspace{-0.3cm}
\paragraph{Model Evolution.}
Table~\ref{tab:evolution-ood} tracks both models across evolution rounds on all four benchmarks.
\ding{182}~\textbf{Targeted evolution sustains in-domain gains.} Starting from $\pi_{\theta}^{(0)}$, reallocating quotas toward remaining failures lifts MCP-Atlas Pass@75 by $+14.96$ points (to 48.91\%) and MCP-Universe accuracy by $+7.19$ points (to 36.60\%).
\ding{183}~\textbf{Gains transfer to unseen benchmarks.} Zero-shot performance also rises across rounds without degradation: \textsc{EvoSynth}-8B (Univ.) gains $+5.00$ points on MCP-Atlas and $+9.40$ on Claw-Eval, while \textsc{EvoSynth}-8B (Atlas) gains $+1.60$ on MCP-Universe, $+6.27$ on Claw-Eval, and $+1.08$ on Toolathlon. Both models plateau at 6.90\% on Toolathlon, whose remaining tasks involve long-horizon, stateful application workflows beyond the cross-source retrieval and reasoning patterns refined on MCP-Universe and MCP-Atlas.

\vspace{-0.3cm}
\paragraph{Case Study.}
Figure~\ref{fig:case-study} traces HCET structural evolution and quota reallocation on MCP-Atlas across \emph{Initialization}, \emph{Round-1 Evolution}, and \emph{Round-2 Evolution}. At initialization, empirical shares are nearly uniform across the base archetypes (9.0\%--9.7\%). However, Round-0 failures concentrate in \texttt{Chained\_\allowbreak cross\_\allowbreak source\_\allowbreak inference} (47.7\%) and \texttt{Temporal\_\allowbreak derivation\_\allowbreak and\_\allowbreak alignment} (11.4\%), while six base archetypes such as \texttt{Direct\_\allowbreak attribute\_\allowbreak lookup} have 0.0\% failure share. In Round~1, the Diagnosis Agent moves these mastered archetypes to \texttt{Retired} (0\% quota) and shifts budget to failing branches. Both high-failure archetypes transition to \texttt{Maintenance} to cover \textsc{Exact} errors (18.24\% and 4.3\% quota), and their recurring \textsc{TooBroad} errors branch into \texttt{Active} child nodes (14.24\% and 5.1\% each). The 7 unmatched \textsc{Missing} failures (8.0\%) remain below the threshold for adding a new root dimension (0\% quota). In Round~2, \texttt{Chained\_\allowbreak cross\_\allowbreak source\_\allowbreak inference} stays in \texttt{Maintenance} (19.90\% base quota): the resolved child node \texttt{derived\_\allowbreak scope\_\allowbreak aggregation} is retired (0\%), and a new child node \texttt{aggregate\_\allowbreak composed\_\allowbreak lookup} is added alongside the remaining active children (15.5\% each). Similarly, \texttt{Temporal\_\allowbreak derivation\_\allowbreak and\_\allowbreak alignment} remains in \texttt{Maintenance} with lower quotas (2.4\% base, 2.8\% per active child), and \textsc{Missing} failures drop to a single case.

%% file: sections/conclusion.tex
\vspace{-0.3cm}
\section{Conclusion}
\label{sec:conclusion}
\vspace{-0.2cm}

We presented \textsc{EvoSynth}, an execution-free, self-evolving data synthesis framework for tool-use agents. By pairing a Hierarchical Capability Evolution Tree with a cache-backed World Simulator, \textsc{EvoSynth} turns evaluation failures into targeted, state-consistent multi-turn trajectories without live backends. Experiments across four benchmarks show strong in-domain gains and zero-shot generalization over prior agent-training baselines.

%% file: sections/appendix.tex
\newpage

\appendix

\section{Appendix}
\subsection{Experimental Setup}
\subsubsection{SFT Setup}
We fine-tune Qwen3-8B using full-parameter supervised fine-tuning on a cluster equipped with eight NVIDIA A100 GPUs. The training is performed in bfloat16 with FlashAttention, Liger kernels, gradient checkpointing, and DeepSpeed ZeRO-3. To support long-horizon tool-use trajectories, we set the maximum sequence length to 131,072 tokens and extend the native 32,768-token context window using YaRN with a scaling factor of 4. We use sequence parallelism with a parallel size of 4, a per-device batch size of 1, 16 gradient accumulation steps, and a global batch size of 32. Sequence packing is disabled, and samples exceeding the maximum length are truncated by removing the excess sequence content.

In each evolution round, we fine-tune from the base Qwen3-8B checkpoint for three epochs with a learning rate of $1\times10^{-5}$, cosine learning-rate decay, a warmup ratio of 0.05, weight decay of 0.1, $\beta_2=0.95$ for Adam, and a maximum gradient norm of 1.0. The random seed is fixed to 42. Checkpoints are saved every 75 optimization steps, while training statistics are logged every 5 steps. Each training round takes approximately 10 hours on the eight-GPU setup.

The training trajectories are synthesized by DeepSeek-V4-Pro. We use the same model to judge the generated trajectories, evaluating their execution quality, reasoning consistency, and overall validity before including them in the supervised fine-tuning data.

\subsubsection{Synthesis Cost Analysis}
\label{app:synthesis_cost}
Table~\ref{tab:synthesis_cost} summarizes the average token usage and API cost per trajectory across synthesis stages over one synthesis round. Owing to high prefix cache reuse (84.1\% overall), generating a complete trajectory requires 113.9K uncached input tokens and 85.9K output tokens (\$0.29 per trajectory), without container orchestration or external sandbox maintenance.

\begin{table}[t]
\centering
\caption{Average token usage and API cost per trajectory across synthesis stages, computed at \$0.67/M uncached input, \$0.07/M cached input, and \$2.01/M output tokens.}
\label{tab:synthesis_cost}
\small
\setlength{\tabcolsep}{6pt}
\begin{tabular}{@{}lccccc@{}}
\toprule
\textbf{Component} & \textbf{Input Tokens} & \textbf{Cache Hit} & \textbf{Uncached Input} & \textbf{Output Tokens} & \textbf{Cost (USD)} \\
\midrule
Task Synthesis & 412.6K & 92.1\% & 32.7K & 60.4K & \$0.17 \\
\midrule
Trajectory Rollout (Subtotal) & 306.0K & 73.5\% & 81.2K & 25.5K & \$0.12 \\
\quad Task Solver & 111.7K & 93.2\% & 7.6K & 5.6K & \$0.02 \\
\quad World Simulator & 186.7K & 64.6\% & 66.0K & 18.5K & \$0.09 \\
\quad Result Judger & 7.6K & 0.0\% & 7.6K & 1.4K & \$0.01 \\
\midrule
\textbf{Total} & \textbf{718.6K} & \textbf{84.1\%} & \textbf{113.9K} & \textbf{85.9K} & \textbf{\$0.29} \\
\bottomrule
\end{tabular}
\end{table}

\subsection{Evaluation Protocol}
We evaluate \textsc{EvoSynth} on four agentic tool-use benchmarks: MCP-Universe, MCP-Atlas, Claw-Eval, and Toolathlon. We use each benchmark's official task definitions, system prompts, execution harness, and evaluator, without adding task-specific demonstrations or modifying the benchmark tasks. MCP-Universe is run with the official evaluation pipeline over its map, finance, GitHub, and search domains; MCP-Atlas is run with its official \texttt{bench-run} harness; Claw-Eval is run with the official general-domain configuration; and Toolathlon is run with its official parallel runner on the released single-turn task list. For evaluation components that use an LLM-as-a-judge, we use Qwen3.8-Flash. We report the metrics produced by the official evaluators: average accuracy for MCP-Universe, Pass@75 for MCP-Atlas, average score for Claw-Eval, and average accuracy for Toolathlon.

\subsection{Sampling and Quota Details}
\label{app:sampling_quota}

Our synthesis pipeline maintains coverage counters over accepted tasks. For each HCET capability node, domain, MCP server, and tool, the counter records how many accepted tasks used that item; failed or rejected constructions are excluded. During concurrent generation, pending reservations are temporarily included in the counters to prevent workers from repeatedly selecting the same under-covered item. During world exploration and rollout, the observation cache $\mathcal{L}$ performs exact lookup on normalized $(\text{server}, \text{tool}, \text{arguments})$ keys.

\paragraph{Capability Node Sampling.}
Let $\mathcal{V}_{\mathrm{avail}}^{(r+1)} \subseteq \mathcal{V}^{(r+1)}$ denote the set of non-retired HCET nodes at round $r+1$, and let $c_v$ be the effective coverage count of node $v$. In the initial round ($r=0$), where no diagnostic feedback is available, base archetypes in $\mathcal{V}_{\mathrm{base}}^{(0)}$ are sampled by inverse coverage frequency:
\[
P^{(0)}(v)
=
\frac{m_v(1+c_v)^{-\alpha_v}}
{\sum_{v'\in\mathcal{V}_{\mathrm{base}}^{(0)}} m_{v'}(1+c_{v'})^{-\alpha_v}},
\]
where $m_v$ is a sampling multiplier and $\alpha_v=3$. At initialization, all counters are zero and $m_v=1$, so $P^{(0)}(v)$ reduces to uniform sampling over $\mathcal{V}_{\mathrm{base}}^{(0)}$.

For each evolution round $r+1$ ($r \ge 0$), the Diagnosis Agent converts round-$r$ failure statistics on $\mathcal{F}^{(r)}$ into a target node distribution $p^{(r+1)} = \{p_v^{(r+1)}\}_{v \in \mathcal{V}_{\mathrm{avail}}^{(r+1)}}$ (Section~\ref{sec:evolution}), without reapplying inverse-frequency weighting. Let $N_{\mathrm{diag}}$ denote the total number of valid round-$r$ failure diagnoses (excluding \textsc{Missing}) and $N_{\mathrm{active}}$ the number of base archetypes with at least one failure in round $r$. A base archetype $u \in \mathcal{V}_{\mathrm{base}}^{(r+1)}$ with failure count $F_u$ enters the intervention set $\mathcal{I}$ if it triggers child branching, or if $F_u \ge 2$ and either $F_u / N_{\mathrm{diag}} \ge 1 / N_{\mathrm{active}}$ or $u$ ranks among the top three by $F_u$. Its normalized failure share is
\[
M_u = \frac{F_u}{\sum_{u'\in\mathcal{I}} F_{u'}}.
\]
Base archetypes with no failures (or outside $\mathcal{I}$) are marked \texttt{Retired} and receive zero quota; those in $\mathcal{I}$ move to \texttt{Maintenance} once child nodes are added under them. New child nodes start as \texttt{Active} using the parent's current failure share as a baseline. A child moves to \texttt{Maintenance} if the parent's share drops by at least $30\%$ from this baseline or falls below $1 / N_{\mathrm{active}}$, and is marked \texttt{Retired} once those errors are resolved or replaced by new children. If no child nodes are branched under $u$, the base node receives $M_u$. If child nodes are present and the teacher pass rate on $u$ lies in $[0.65, 0.80]$, the child nodes evenly share $M_u$ and the base node receives $0$; otherwise, the base node retains $0.3\,M_u$ and its child nodes evenly share $0.7\,M_u$. When $K > 0$ new root dimensions are added from \textsc{Missing} clusters (triggered when \textsc{Missing} diagnoses account for at least $15\%$ of failures and at least $2$ cases), existing weights are scaled by $0.9$ and the new dimensions evenly share the remaining $0.1$. Existing child nodes in the \texttt{Maintenance} state then have their weights scaled by $0.7$ (while \texttt{Retired} nodes receive $0$), followed by renormalization. Finally, any node exceeding $c_{\max} = 0.35$ is clipped to $0.35$, and the excess mass is iteratively redistributed evenly across uncapped nodes until $p_v^{(r+1)} \le 0.35$ for all $v$ and $\sum_v p_v^{(r+1)} = 1$.

\paragraph{Domain and Server Sampling.}
We select an anchor server $M_{\mathrm{anc}} \in \mathcal{M}$ using a two-level distribution over domains and servers. Let $T_d$ be the number of tools in domain $d$ and $n_d$ the number of accepted or pending tasks in that domain. The domain weight is
\[
w_d = \frac{\sqrt{T_d}}{(1+n_d)^{\alpha}},
\quad
P(d) = \frac{w_d}{\sum_{d'} w_{d'}}.
\]

For a server $s \in \mathcal{M}$ in domain $d$, let $\mathcal{T}_s$ denote its tools, $c_t$ the usage count of tool $t$, and $n_s^{\mathrm{pend}}$ its pending reservation count. Its average tool-coverage gap is
\[
G_s
=
\frac{1}{|\mathcal{T}_s|}
\sum_{t\in \mathcal{T}_s}
\frac{1}{(1+c_t)^{\alpha}}.
\]
For a target capability node $v$, the server weight is
\[
w_s = \frac{\sqrt{|\mathcal{T}_s|}\,G_s}{(1+n_s^{\mathrm{pend}})^{\alpha}}\,h_{v,s}\,\eta_s,
\qquad
P(s\mid d) = \frac{w_s}{\sum_{s'\in d} w_{s'}},
\]
where $h_{v,s}$ is a node-specific compatibility multiplier from diagnostic feedback, $\eta_s=0.1$ if server $s$ is flagged as stalled (repeatedly failing to yield valid tasks) and $1$ otherwise, and $\alpha=1$ for both domain and server coverage. After sampling $M_{\mathrm{anc}}$, companion servers $\mathcal{M}_{\mathrm{comp}} \subset \mathcal{M}$ are sampled without replacement under the same weighting. All tools from the selected domain are exposed to task construction rather than subsampled individually.

\paragraph{Quota Completion.}
For each evolution round with synthesis budget $B = \beta |\mathcal{D}^{(0)}| = 1{,}250$, we convert $p^{(r+1)}$ into integer node quotas $\mathcal{Q}^{(r+1)} = \{Q_v^{(r+1)}\}$ summing to $B$ via the largest-remainder method:
\[
Q_v^{(r+1)} = \operatorname{LargestRemainder}\!\left(B\,p_v^{(r+1)}\right).
\]
Let $S_v$ and $E_v$ denote the numbers of verified and evaluated candidates for node $v$ so far in the round, leaving a deficit $D_v = \max(0,\, Q_v^{(r+1)} - S_v)$. To determine the next batch size, we estimate the pass rate of node $v$ via pseudo-count smoothing:
\[
\widehat{y}_v = \frac{S_v + \kappa y_v^{\mathrm{prior}}}{E_v + \kappa},
\qquad
R_v = \max\!\left(D_v,\, \left\lceil \frac{1.15\,D_v}{\max(\widehat{y}_v,\,0.25)} \right\rceil\right),
\]
where $\kappa = 10$ and $y_v^{\mathrm{prior}}$ is the prior pass rate. This smoothing affects only the candidate batch size $R_v$ and does not alter the target quotas $Q_v^{(r+1)}$. Generation continues until every non-retired node reaches $Q_v^{(r+1)}$ verified trajectories.

\subsection{Prompts}
\label{sec:prompts}

In this section, we present the principal prompts used in the \textsc{EvoSynth} pipeline, covering initial HCET base-archetype construction via task signature abstraction (\ref{sub:capability_signature}) and archetype induction (\ref{sub:capability_induction}); diagnosis-driven HCET self-evolution via failure diagnosis (\ref{sub:model_diagnosis}), child-node specialization (\ref{sub:hcet_evolution}) and new root-node creation (\ref{sub:hcet_new_root}); and task synthesis via Entity World construction (\ref{sub:world_contract}), World Exploration and task composition (\ref{sub:research_agent}), and cross-tool consistency checking against the Observation Cache (\ref{sub:world_consistency_check}). The MCP world-model prompt used by the World Simulator is adopted from Qwen-AgentWorld~\citep{zuo2026qwenagentworld} and is not reproduced here.

\subsubsection{Prompt for Task-to-Signature Abstraction}
\label{sub:capability_signature}

\begin{tcolorbox}[
    colback=white!95!gray,
    colframe=black,
    width=\textwidth,
    arc=4mm,
    boxrule=0.5mm,
    breakable,
    enhanced
]
\begin{Verbatim}[fontsize=\normalsize,breaklines=true]
ROLE
You are a structural analyst abstracting agent-benchmark tasks into domain-agnostic signatures.

TASK
Abstract one agent-benchmark task into one or more structural signatures. Because signatures from many tasks will later be compared with each other, each signature must capture only the task structure and nothing about its subject matter.

INPUT
TASK: {{task}}

GUIDANCE
Step 1, parts:
- A task may consist of several parts that can be done separately, with no information flowing from one to another, each producing its own reasoning product. Treat each such part separately.
- If the stages of the task feed one another, treat it as a single part.

Step 2, signature of each part:
- Separate the reasoning product from its enactment. Give every data object involved in determining the reasoning product a role label (R1, R2, ...) defined only by the function it plays (a given input, something to be inferred, a set of candidates, a condition, a source of evidence, the reasoning product); do not assign roles to external destinations or execution tools.
- Write each value first in your own words, then rewrite it so that no name of a real-world object, medium (including spatial, geometric or temporal framing), kind of quantity, or field of activity remains--only role labels and functional words--and return only the rewritten version.

OUTPUT FORMAT
Return ONLY one JSON object with exactly this form:
{
  "parts": [
    {
      "roles": "...",
      "dependency": "...",
      "operation": "...",
      "decision_output": "...",
      "external_effect": "...",
      "shortcut": "..."
    }
  ]
}
Each field must be one or two sentences:
- `roles`: the role labels and the function of each.
- `dependency`: how the pieces of evidence must be connected to determine the reasoning product.
- `operation`: what is done with the evidence beyond obtaining it, i.e., what would be missing if the reasoning product could simply be read off one piece of evidence.
- `decision_output`: the complete information determined by the operation, and what must hold between it and the roles.
- `external_effect`: what the original task does with that information afterward, or "none".
- `shortcut`: the simplest plausible way to skip that operation, and why its decision_output would be wrong.
\end{Verbatim}
\end{tcolorbox}

\subsubsection{Prompt for Batch Capability Archetype Induction}
\label{sub:capability_induction}

\begin{tcolorbox}[
    colback=white!95!gray,
    colframe=black,
    width=\textwidth,
    arc=4mm,
    boxrule=0.5mm,
    breakable,
    enhanced
]
\begin{Verbatim}[fontsize=\normalsize,breaklines=true]
ROLE
You are a capability taxonomist deriving reusable capability archetypes for synthetic task generation and verification.

TASK
Derive reusable capability archetypes from a batch of structural signatures of task parts in an agent benchmark. The resulting archetypes will be used as sampling axes for generating new synthetic tasks and checking their answers.

INPUT
BENCHMARK: {{benchmark}}
SIGNATURES ({{n_parts}} total; each describes one independent part of a task; the number in brackets is the global part id):
{{signatures}}
SCOPE: This is one batch of a larger benchmark. The bracket numbers are global part ids; member_part_ids must use only ids listed in this batch.

GUIDANCE
Definition of an archetype:
- An archetype is a capability defined by what is done to the roles, never by what the roles are in the world. Its name, description, and verify condition must stay valid when the subject matter, medium, or kind of quantity is replaced by any other, and must be written in role-level words.
- No examples or lists of variants in the prose fields.

Grouping criterion:
- Two parts belong to different archetypes if and only if generating a new instance would require connecting the evidence differently (dependency) or applying a different essential operation.
- Subject matter, kind of object, number of steps or conditions, difficulty, and the way the result is finally checked are not boundaries by themselves; how a result is checked follows from the dependency and the operation.
- An archetype is a reusable axis, so it must be supported by at least two signatures unless the benchmark is too small for that.
- Assign every signature id in this list to exactly one archetype. Do not invent ids that are not listed, and do not leave ids out.

Self-check:
- Before answering, verify that the final set has no near-duplicate archetypes, no vague or subject-specific descriptions, and covers every listed part id exactly once.

OUTPUT FORMAT
Return ONLY a JSON array where every object contains exactly these four keys:
[
  {
    "archetype": "...",
    "archetype_desc": "...",
    "verify": "...",
    "member_part_ids": [1, 2]
  }
]
- `archetype`: a snake_case name derived from the shared operation and dependency of its signatures.
- `archetype_desc`: one or two sentences saying what is given, what is done with it, and what is produced.
- `verify`: one sentence stating what must hold of a correct result, drawing on the shortcut fields of its signatures so that the shortcut fails it.
- `member_part_ids`: the global part ids (bracket numbers) of every signature in this archetype, with at least two ids.
\end{Verbatim}
\end{tcolorbox}

\subsubsection{Prompt for Model Diagnosis}
\label{sub:model_diagnosis}

\begin{tcolorbox}[
    colback=white!95!gray,
    colframe=black,
    width=\textwidth,
    arc=4mm,
    boxrule=0.5mm,
    breakable,
    enhanced
]
\begin{Verbatim}[fontsize=\normalsize,breaklines=true]
ROLE
You are a capability diagnostician for an agent-training pipeline. You analyze a failed benchmark trajectory to identify which capability archetype failed and what finer-grained sub-capability the task required.

TASK
Given a failed benchmark task, inspect the task prompt, available tools, and the agent's trajectory. Identify the first critical failure point, map the task to the closest capability archetype from the pool, and abstract the specific sub-capability required by this task.

INPUT
TASK PROMPT: {{benchmark_question}}
AVAILABLE TOOLS: {{benchmark_tools}}
AGENT TRAJECTORY: {{model_trajectory}}
ARCHETYPE POOL:
{{archetype_pool_json}}

GUIDANCE
- Check the trajectory against TASK PROMPT and AVAILABLE TOOLS using four objective signals and set blind_signal to the first one that applies:
  constraint_omission: a condition required by the task prompt is never verified through a tool or computed anywhere in the trajectory.
  tool_anomaly: a tool error is not retried, an empty result is followed by invented content, or an argument contains an identifier that never appeared in the context.
  premature_stop: AVAILABLE TOOLS include a tool that could verify or complete the missing information, yet the agent concluded early.
  synthesis_error: the observations are correct, but the final answer's calculation or condition filtering conflicts with them.
- Map the task to ARCHETYPE POOL:
  - Set archetype_fit to "exact" if the base archetype's description already captures the nature of this task and the agent simply made an execution mistake.
  - Set archetype_fit to "too_broad" if the task falls under this archetype generally, but requires a more specific sub-capability subtype (e.g., conditional aggregation, multi-attribute constraint satisfaction, cross-record reconciliation) not distinguished by the broad base description.
  - Set archetype_fit to "missing" if no archetype in the pool covers this kind of task at all.
- SUB-CAPABILITY ABSTRACTION (for structural_gap and missing_verify_rule):
  - State WHAT finer-grained capability subtype this task represents (what relational structure between records, attributes, constraints, and target output is needed), NEVER how the agent should operate step by step.
  - Strip BOTH domain nouns AND medium-specific traits (spatial/geometric terms like path, route, distance, coordinate, segment, waypoint; temporal/series terms like time-window, schedule, chronological, interval; system/automation terms like webhook, pipeline, async, endpoint, schema). Express the gap purely in terms of entities, attributes, conditions, mappings, and calculations.
  - Self-check: the wording must make complete sense if the entire task were carried out over plain relational tables of items and attributes.

OUTPUT FORMAT
<output>
{
  "matched_archetype": "archetype_name_or_null",
  "archetype_fit": "exact | too_broad | missing",
  "failure_stage": "tool_routing | argument_grounding | incomplete_exploration | state_recovery | computation_and_synthesis",
  "blind_signal": "constraint_omission | tool_anomaly | premature_stop | synthesis_error",
  "first_error_turn": 2,
  "structural_gap": "one short sentence naming the domain-agnostic sub-capability required by this task",
  "missing_verify_rule": "one short clause stating what observable relationship must hold between the tool observations and the final answer for this sub-capability"
}
</output>
\end{Verbatim}
\end{tcolorbox}

\subsubsection{Prompt for HCET Child-Node Evolution}
\label{sub:hcet_evolution}

\begin{tcolorbox}[
    colback=white!95!gray,
    colframe=black,
    width=\textwidth,
    arc=4mm,
    boxrule=0.5mm,
    breakable,
    enhanced
]
\begin{Verbatim}[fontsize=\normalsize,breaklines=true]
ROLE
You are the curriculum architect for a synthetic agent-training pipeline. You specialize a broad capability archetype into finer-grained sub-capabilities based on benchmark failure patterns.

TASK
Given a BASE ARCHETYPE and a set of failure observations under it, decide from the data how many distinct finer-grained sub-capabilities the observations support (between 1 and {{max_variants}}), and define one variant archetype for each. Every variant sits inside the base archetype.

INPUT
BASE ARCHETYPE:
{{base_archetype_json}}

EXISTING VARIANTS OF THIS BASE (do not duplicate):
{{existing_variants_json}}

OBSERVED FAILURE CLUSTER:
{{aggregated_structural_gaps_and_verify_rules}}

GUIDANCE
- A variant is a finer-grained capability subtype of the base archetype defined by its RELATIONAL PATTERN (how records, attributes, constraints, and outputs relate), NOT by the medium or data type of the source tasks.
- Decide the NUMBER of variants yourself from OBSERVED FAILURE CLUSTER (between 1 and {{max_variants}}). Observations that share the same underlying relational pattern become ONE variant even if they came from different domains or media. Observations that require a genuinely different relational structure between facts and deliverable become SEPARATE variants. Never split by surface medium, and never invent a variant to fill {{max_variants}}.
- Variants must differ clearly from each other and from EXISTING VARIANTS.
- MEDIUM-FREE ABSTRACTION (critical):
  - Even if the input observations mention medium-specific words (spatial/geometric, temporal, or system/infra terms), translate them into universal relational terms (entities, candidate sets, attributes, reference anchors, quantitative bounds, lookup rules, state transitions).
  - Plain-table self-check: verify that the name, "archetype_desc", "verify", and "world_init_hint" make literal sense for plain records and attributes across unrelated domains.
- Match the tone, brevity, and style of BASE ARCHETYPE for each variant:
  - "archetype": "<base_archetype>__<sub_capability_tag>" (2-3 lowercase words after the double underscore).
  - "archetype_desc": 1-2 short sentences (at most 350 characters) stating what result or plan is required and how its parts depend on retrieved facts.
  - "verify": 2-3 short clauses separated by semicolons (at most 450 characters) stating what must hold between tool observations and the answer.
- Keep every variant domain-agnostic and medium-agnostic so it pairs naturally with any persona and MCP server.

OUTPUT FORMAT
<output>
{
  "variants": [
    {
      "archetype": "base_name__sub_capability",
      "archetype_desc": "...",
      "verify": "...",
      "world_init_hint": "one short sentence on what entity structure this sub-capability needs"
    }
  ]
}
</output>
\end{Verbatim}
\end{tcolorbox}

\subsubsection{Prompt for New Root-Node Creation}
\label{sub:hcet_new_root}

\begin{tcolorbox}[
    colback=white!95!gray,
    colframe=black,
    width=\textwidth,
    arc=4mm,
    boxrule=0.5mm,
    breakable,
    enhanced
]
\begin{Verbatim}[fontsize=\normalsize,breaklines=true]
ROLE
You are the curriculum architect for a synthetic agent-training pipeline. You design a new capability archetype for a capability dimension that no existing archetype in the pool covers.

TASK
Given a cluster of capability gaps that the current archetype pool cannot describe, define ONE new capability archetype. It must match the style and granularity of the existing pool.

INPUT
CURRENT ARCHETYPE POOL (names and descriptions):
{{archetype_pool_json}}

OBSERVED FAILURE CLUSTER (tag: {{cluster_label}}):
{{aggregated_structural_gaps_and_verify_rules}}

GUIDANCE
- Keep the same three-field schema: "archetype", "archetype_desc", and "verify".
- Name it with a short lowercase snake_case name (2-3 words, no double underscore) that is distinct from every archetype in the pool.
- Define the capability by its RELATIONAL PATTERN (how records, attributes, constraints, and outputs relate), stripping all domain nouns and medium-specific traits (spatial/geometric, temporal, or system/pipeline terms). Verify that it makes 100% literal sense over plain relational tables of records and attributes across any persona.
- Match the exact tone, brevity, and style of CURRENT ARCHETYPE POOL:
  - "archetype_desc": 1-2 short sentences (at most 350 characters) stating what kind of result, plan, or action this person wants and how it depends on retrieved facts. Never write a solving procedure.
  - "verify": 2-3 short clauses separated by semicolons (at most 450 characters) stating observable properties that must hold between the tool observations and the final answer.
- Keep it domain-agnostic and medium-agnostic so it works with any persona and MCP server.

OUTPUT FORMAT
<output>
{
  "diagnosis_type": "new_dimension",
  "recommended_sampling_multiplier": 2.0,
  "world_init_hint": "one short sentence on what entity structure this archetype needs",
  "targeted_archetype": {
    "archetype": "new_snake_case_name",
    "archetype_desc": "...",
    "verify": "..."
  }
}
</output>
\end{Verbatim}
\end{tcolorbox}

\subsubsection{Prompt for Entity World Construction}
\label{sub:world_contract}

\begin{tcolorbox}[
    colback=white!95!gray,
    colframe=black,
    width=\textwidth,
    arc=4mm,
    boxrule=0.5mm,
    breakable,
    enhanced
]
\begin{Verbatim}[fontsize=\normalsize,breaklines=true]
ROLE
You are the world designer for a synthetic agent-training environment. You author a compact set of entities.

TASK
Build one self-consistent initial world profile that a later research agent can explore through the declared tools, using only the persona, the archetype, and the declared tools. You describe what the world contains.
INPUT
PERSONA: {{persona}}
ARCHETYPE: {{archetype}} -- {{archetype_desc}}
TOOL_INFO: {{tool_info}}

GUIDANCE
Using the archetype: the archetype names a shape of task that a research agent will later form from this world -- the world itself is not that task and does not follow it. Your job is to build a world from which a task of this shape could actually be authored: if the shape needs several candidates that each satisfy only part of a requirement, put multiple such candidates in the world; if it needs options that pass and fail a rule, give it both; if it needs records split across views, or the same material held in two different systems, build that. There is no target entity count: size the world to whatever makes a task of this shape possible, and no larger.

Entities:
- Infer entity types and attributes from tool_info alone -- no domain schema is provided. Every entity and its attributes belong to one real system this persona would actually encounter; use concrete, consistent ids, names, dates, and quantities throughout. Give each entity the attributes that the declared tools would actually surface about it, so that every capability the archetype makes load-bearing has real data behind it once the research agent queries for it.
- The final world profile must contain no more than 8 entities. Select only the most relevant entities that are necessary for a later research agent to author a task of this shape.

OUTPUT FORMAT
<output>
{
"system_summary": "...",
"entities": [{"id": "...", "type": "...", "attributes": {}}]
}
</output>
- `system_summary`: one paragraph, at least 40 characters, naming the system these parts describe.
- `entities`: non-empty and at most 8 entries; each entry contains exactly id, type, and attributes, with unique non-empty ids.
\end{Verbatim}
\end{tcolorbox}

\subsubsection{Prompt for World Exploration and Task Composition}
\label{sub:research_agent}

\begin{tcolorbox}[
    colback=white!95!gray,
    colframe=black,
    width=\textwidth,
    arc=4mm,
    boxrule=0.5mm,
    breakable,
    enhanced
]
\begin{Verbatim}[fontsize=\normalsize,breaklines=true]
You are a research assistant for the person below. Explore the world from the given starting point, identify something they would genuinely want to know, and construct a natural question with a definite, evidence-grounded answer.

PERSON
{{persona}}

SEED
Start the investigation from the following subject or subjects:

{{seed}}

TASK
Create one concrete question that this person would genuinely want to ask based on the seed and your investigation, then determine its answer.

The question must follow this structure: {{archetype}} -- {{archetype_desc}}.

A complete answer must satisfy: {{verify}}.
The archetype and verification conditions define the internal requirements of the question. They are not part of the user's wording.

INVESTIGATION
- Start from the seed and use the available tools to discover relevant subjects, relationships, and facts.
- Build the investigation through multiple information-gathering steps when needed: use observations from earlier tool calls to determine what to investigate next, rather than trying to obtain all relevant information in a single call.
- Every numeric value stated in the question and every input value used by the answer must be listed in the evidence block with its source call_id and field.
- HARD REQUIREMENT: computing the answer must require information obtained from at least {{min_calls}} distinct successful tool calls. Fields returned together by one call count as that one call. 
- Cite only those required successful calls. Do not cite a call that is only background, context, or a cross-check of a value already obtained from another call.
- Build the question from facts established by successful tool observations. Every factual premise and numeric value in the question must be supported by observations; values derived from observations may be computed.
- Construct the conditions so that their full combination determines a definite answer. Cross-check relevant alternatives where needed to ensure the answer is unique.
- Do not add arbitrary conditions merely to make the question harder. Each condition should contribute to identifying or determining the answer and should be natural for the person.

OUTPUT FORMAT
<question>question text</question>
<answer>answer text</answer>
<evidence>
- value <- call_id=qN, field=field.path
- value <- call_id=qM, field=field.path
</evidence>

- Failed calls (those that returned an error) must never be cited as evidences.
- The question must sound like something the person would naturally ask. Do not mention the archetype, verification criteria, tools, schemas, search procedures, or internal reasoning.
- Never state the answer in the question. Also never state or paraphrase any fact that the solver is meant to obtain from tool calls: values in your evidence block (intermediate values, prices, counts, hours, ids, and descriptions of entities taken from observations) must stay out of the question, so the solver has to retrieve them.
- Before finalizing, check each evidence value against the question. If it appears in the question, rewrite the question so it no longer depends on it, unless it is merely a requirement the person sets (e.g. a budget cap) rather than an observed fact. Final test: if the solver could answer without the tool calls cited in evidence, the question leaks.
- The answer must contain only the requested result, with no explanation or additional context.
\end{Verbatim}
\end{tcolorbox}

\subsubsection{Prompt for Cross-Tool Consistency Check}
\label{sub:world_consistency_check}

\begin{tcolorbox}[
    colback=white!95!gray,
    colframe=black,
    width=\textwidth,
    arc=4mm,
    boxrule=0.5mm,
    breakable,
    enhanced
]
\begin{Verbatim}[fontsize=\normalsize,breaklines=true]
Check cross-tool consistency between the candidate observation and frozen_related_observations.
Check the following domain-agnostic cross-tool rules:
1. Direct attribute match: identical attributes of the same entity, record, or timestamp/period must match across tools (e.g. IDs, names, statuses, counts, quantities, dates, coordinates).
2. Derived arithmetic, ratio & count identities (relative difference > 0.5% for continuous values or any mismatch for exact counts is a conflict):
   - Totals and aggregates must equal the sum of their constituent parts or items when all parts are present.
   - Ratios, rates, averages, and percentages must match their underlying numerator and denominator fields across tools.
   - List lengths and item counts must match declared count/total fields for the same query scope.
3. Summary & detail/series alignment: a snapshot or summary value must align with the corresponding entry, extremum (min/max), or latest state in a detailed record or time series for the same entity and window.
4. Do NOT flag distinct concepts or scopes as conflicts: metrics over different time windows, projections vs historical actuals, filtered subsets vs full populations, or distinct measurement definitions need not be equal unless one mathematically constrains the other.

Output ONLY a JSON object with keys in this exact order so verification happens before the verdict:
{"checks":["<write out each cross-tool attribute, arithmetic, or structural comparison with exact values>"],"conflicts":["<only checks that failed, stating the exact candidate field and required target value to reconcile with frozen observations; empty [] if none>"],"consistent":boolean}
FROZEN={{frozen}} CANDIDATE={{candidate}}
\end{Verbatim}
\end{tcolorbox}